%% file: main.tex
\pdfoutput=1
\documentclass[conference]{IEEEtran}
\IEEEoverridecommandlockouts
\usepackage{times}

\usepackage[numbers,sort&compress]{natbib}
\usepackage{multicol}
\usepackage[bookmarks=true]{hyperref}
\usepackage{xcolor}
\usepackage{graphicx}
\usepackage{tikz}
\usetikzlibrary{positioning,arrows.meta}
\usepackage{amsmath,amssymb}
\usepackage[linesnumbered]{algorithm2e}

\newcommand{\mosaic}{\textsc{Mosaic}}
\newcommand{\lmosaic}{\textsc{Lazy-Mosaic}}
\newcommand{\fmosaic}{\textsc{Fast-Mosaic}}

\RestyleAlgo{ruled}
\SetAlgoNlRelativeSize{0}
\SetKw{Continue}{continue}
\SetKw{KwAnd}{and}
\newcommand{\ve}[1]{\boldsymbol{#1}}
\newcommand{\gcert}{G_{\mathrm{cert}}}
\newcommand{\gopt}{G_{\mathrm{opt}}}
\newcommand{\pool}{\mathcal{W}}    
\definecolor{newline}{RGB}{0,90,170}

\makeatletter
\def\@begintheorem#1#2{\@IEEEtmpitemindent\itemindent\topsep 0pt\rmfamily\trivlist%
    \item[\hskip \labelsep{\indent\bfseries #1\ #2.}]\itemindent\@IEEEtmpitemindent\itshape}
\def\@opargbegintheorem#1#2#3{\@IEEEtmpitemindent\itemindent\topsep 0pt\rmfamily\trivlist%
    \item[\hskip\labelsep{\indent\bfseries #1\ #2\ (#3).}]\itemindent\@IEEEtmpitemindent\itshape}
\makeatother

\begin{document}

\title{\fmosaic{}: Parallel Skill-Centric Manipulation Planning via Non-Sequential Search}

\author{
  Itamar Mishani\thanks{$^{*}$ Equal contribution.}\thanks{$^{1}$ Robotics Institute, School of Computer Science, Carnegie Mellon University, Pittsburgh, PA, United States. \texttt{\{imishani, mukundkr, maxim\}@cs.cmu.edu}}$^{*,1}$,
  Mukund Krishnakumar$^{*,1}$,
  Oren Salzman\thanks{$^{2}$ Department of Computer Science, Technion, Israel Institute of Technology, Haifa, Israel. \texttt{osalzman@cs.technion.ac.il}}$^{2}$,
  and Maxim Likhachev$^{1}$
}



%

\maketitle

\input{sections/abstract}

\IEEEpeerreviewmaketitle

\input{sections/introduction}

\input{sections/related}

\input{sections/method}

\input{sections/experiments}

\input{sections/conclusion}


\bibliographystyle{plainnat}
\bibliography{references}

\clearpage
\input{sections/appendix}

\end{document}

%% file: sections/abstract.tex
\begin{abstract}
Composing diverse skills enables robots to solve long-horizon manipulation tasks.
Yet planning such compositions is computationally expensive, as it requires searching a vast space of parameterized skill sequences while evaluating candidate skills with a high-fidelity world model, such as a physics simulator. This leads to prohibitively long planning times, which limits the use of skill planners in online deployment.
We introduce \fmosaic{}, a parallel skill-centric planner that distributes these evaluations asynchronously across many workers. The key insight is that in non-sequential planning, as in \mosaic{}~\cite{mosaic} and its variant \lmosaic{}~\cite{lazymosaic}, different parts of a plan can be evaluated without waiting for one another.
In sequential planning, each skill starts from a state that earlier skills produce, so a plan of $L$ skills needs $L$ evaluations in sequence, however many workers are available.
In non-sequential planning, \emph{generators} can produce behaviors from sampled states and \emph{connectors} link them, so the number of evaluations in sequence need not grow with $L$, and added workers can shorten planning time even on long horizons.
Exploiting this structure, \fmosaic{} decouples plan construction from skill evaluation to sample skills, evaluate them, and validate candidate plans in parallel.
On simulated cluttered manipulation tasks, \fmosaic{} achieves significant speedups over baselines while solving more tasks, often reducing planning time from dozens or hundreds of seconds to a few seconds. On a physical robot, this enables online full-horizon planning and replanning during execution in response to perception updates. Visit \href{https://skill-mosaic.github.io/}{\texttt{skill-mosaic.github.io/}}.
\end{abstract}

%% file: sections/introduction.tex
\section{Introduction}
\label{sec:introduction}

Long-horizon manipulation requires searching over candidate sequences of skills in which early physical interactions make later ones possible. A push, for example, may clear the way for a grasp without bringing the target any closer to its goal. Planning over these sequences requires predicting what each skill does to the world, which in contact-rich settings relies on a high-fidelity world model, such as a physics simulator~\cite{saleem2020selective,mosaic}. Making such world-model evaluations affordable is central both to solving densely cluttered tasks within a practical time budget and to enabling online planning and mid-execution replanning when physical interactions deviate from expectations.

\mosaic{}~\cite{mosaic}, a skill-centric planner, queries this simulator for every skill it considers, and these evaluations account for most of its planning time. Its lazy variant \lmosaic{}~\cite{lazymosaic} speeds up planning by avoiding many of them using a second, cheap learned skill-effect world model. Even so, planning often remains too slow for online use. A single physics evaluation does not get faster with more CPU cores, leaving dozens of cores on a modern workstation idle during a serial search. Parallel workers can share these evaluations, yet both planners run serially and leave the inherent parallelism of their non-sequential search unused.

\input{figures/dependencies_col}

We call the number of evaluations that must run in sequence to produce a plan its \emph{span}. Planning with skills is commonly done via sequential search, as in the options framework~\cite{sutton1999options} and skill chaining~\cite{konidaris2009skillchaining}, where each skill is applied from a state that earlier skills have already reached. Step $k$ of a plan therefore cannot be evaluated before the $k-1$ steps that lead to it, so the plan's span equals its length and additional workers add breadth to the search but not depth. The same limit applies to any skill-calling planner, including a language-model agent~\cite{yao2023react,merler2026coding,mishra2026tampagent}, to the extent that each call waits for the outcome of earlier ones. By contrast, \mosaic{} and \lmosaic{} search non-sequentially. They build a graph of behaviors, that is, skills applied with specific parameters, from two complementary families of skills. \emph{Generators} produce its vertices, and a generator does not have to start from a state that the search has already reached. It may start from a sampled state, producing for example a grasp of the target before the search knows how the target becomes graspable. \emph{Connectors} produce its edges, each linking two vertices that already exist. Our key insight is that the generator--connector decomposition of non-sequential search decouples the order in which skills are evaluated from their order in the plan, so different parts of a plan can be evaluated in parallel and its span need not grow with plan length (Fig.~\ref{fig:dependencies}).

We introduce \fmosaic{}, a parallel skill-centric planner that decouples the search over skills from the computation of their outcomes. A central planner process manages the search graph while a pool of workers asynchronously samples skills, evaluates them, and, when a cheap world model is used as in \lmosaic{}, validates candidate plans in parallel using a shared batched GPU world-model server. Unlike parallel search algorithms that preserve cost-bound expansion order or assume known edge endpoints (Sec.~\ref{sec:related}), \fmosaic{} dispatches and merges evaluations in any order once their inputs exist. Since evaluations in sequence cannot be shared among workers, our central hypothesis is that the span of a planner's plans limits how much added workers lower its planning time. By exploiting the low span of a mosaic graph, \fmosaic{} scales steeply with parallel workers to solve more tasks in dense clutter and plan fast enough for online execution and full-horizon replanning on a physical robot.

Our contributions are threefold:
\begin{itemize}
    \item We introduce \fmosaic{}, an asynchronous parallel skill-centric planner that distributes skill evaluation and candidate-plan validation across workers (Sec.~\ref{sec:parallel}).
    \item We formalize evaluation dependencies through plan span, showing that in a mosaic graph span need not grow with plan length and grows only logarithmically in graph size in expectation (Sec.~\ref{sec:dependencies}).
    \item We test this hypothesis across eight planners, including sequential baselines, a parallel roadmap, independent serial runs, and two language-model agents, in cluttered simulation and physical-robot trials demonstrating online planning and fast full-horizon replanning (Sec.~\ref{sec:experiments}).
\end{itemize}

%% file: figures/dependencies_col.tex
\begin{figure}[t]
\centering
\begin{tikzpicture}[x=1cm,y=1cm,
  img0/.style={path picture={\node at (path picture bounding box.center) {\includegraphics[width=1.16cm]{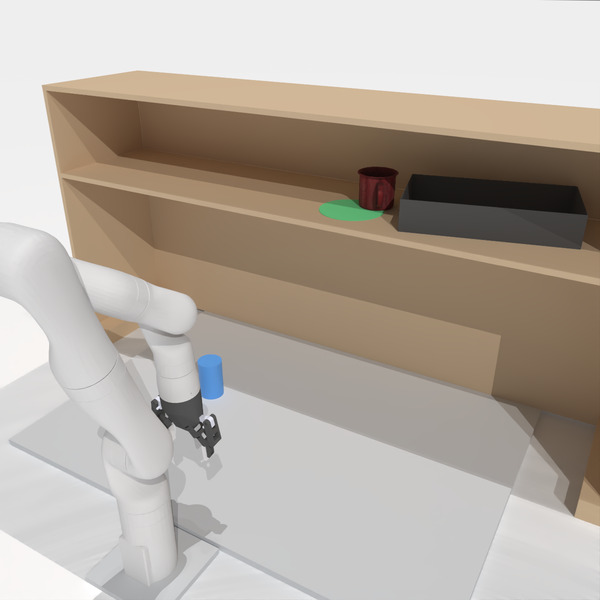}};}},
  img1/.style={path picture={\node at (path picture bounding box.center) {\includegraphics[width=1.16cm]{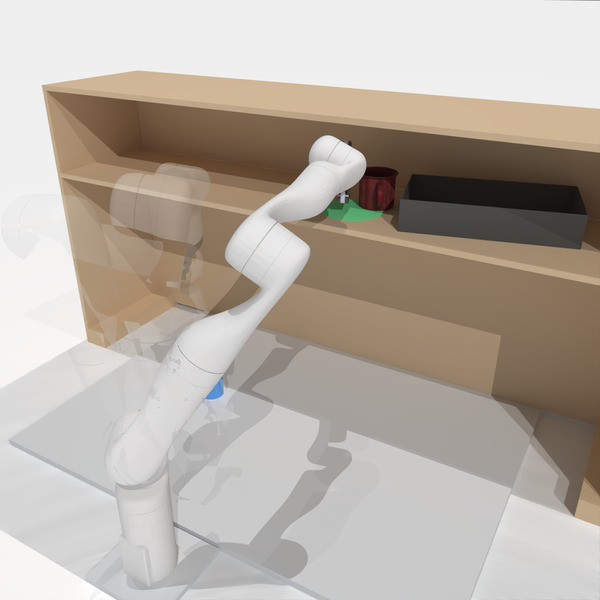}};}},
  img2/.style={path picture={\node at (path picture bounding box.center) {\includegraphics[width=1.16cm]{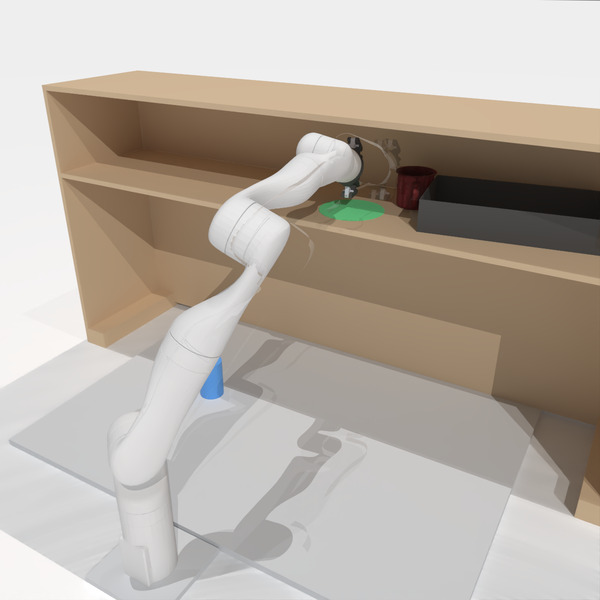}};}},
  img3/.style={path picture={\node at (path picture bounding box.center) {\includegraphics[width=1.16cm]{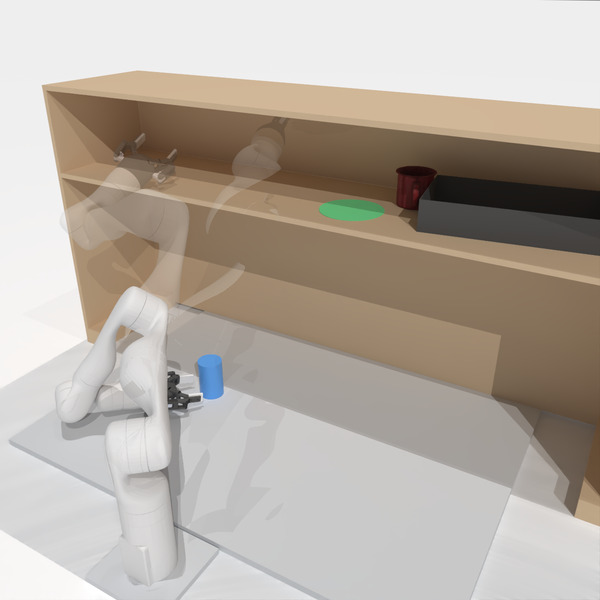}};}},
  img4/.style={path picture={\node at (path picture bounding box.center) {\includegraphics[width=1.16cm]{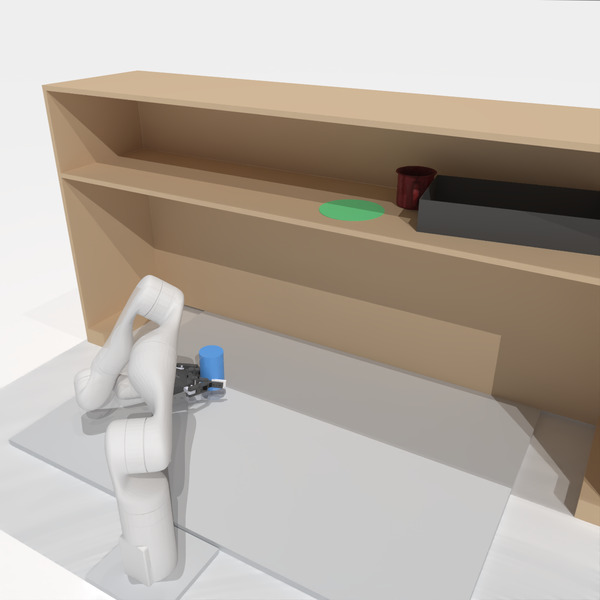}};}},
  img5/.style={path picture={\node at (path picture bounding box.center) {\includegraphics[width=1.16cm]{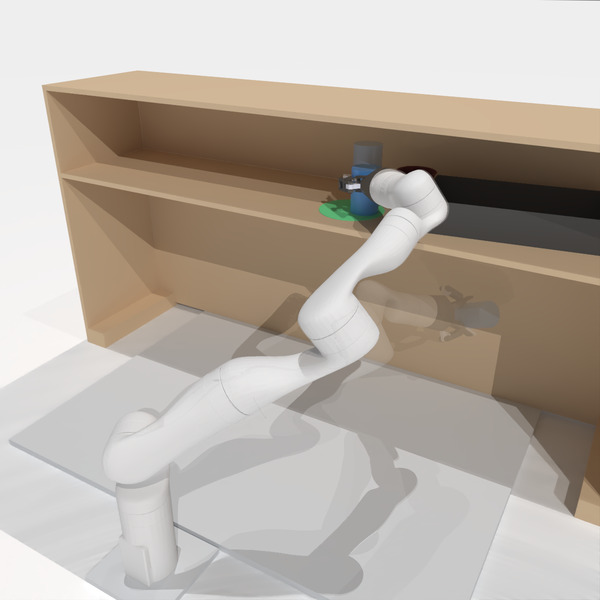}};}},
  img6/.style={path picture={\node at (path picture bounding box.center) {\includegraphics[width=1.16cm]{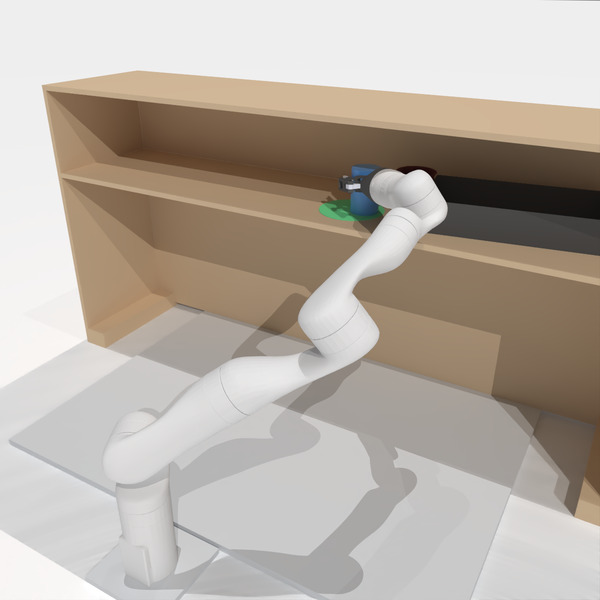}};}},
  gen/.style={circle,draw=cgen,line width=1.3pt,minimum size=1.1cm,inner sep=0pt},
  con/.style={rectangle,rounded corners=2pt,draw=ccon,line width=1.3pt,minimum size=1.02cm,inner sep=0pt},
  skl/.style={rectangle,rounded corners=2pt,draw=black,line width=1.1pt,minimum size=0.96cm,inner sep=0pt},
  ends/.style={circle,draw=dpink,line width=1.3pt,minimum size=1.1cm,inner sep=0pt},
  lnk/.style={line width=1pt},
  arr/.style={line width=1pt,-{Stealth[length=1.5mm,width=1.4mm]}},
  bar/.style={rectangle,rounded corners=0.6pt,minimum width=1.12cm,minimum height=2.6mm,inner sep=0pt,font=\tiny},
  bdg/.style={circle,draw=black,line width=0.4pt,minimum size=2.9mm,inner sep=0pt,font=\tiny\bfseries},
  lab/.style={font=\scriptsize,inner sep=1pt},
  tl/.style={font=\tiny,inner sep=1pt},
  ttl/.style={font=\scriptsize,anchor=west,inner sep=0pt}]
\definecolor{dpink}{HTML}{EFA9B4}
\definecolor{cgen}{HTML}{A8CAEA}
\definecolor{ccon}{HTML}{FF625F}
\definecolor{cskl}{HTML}{BFBFBF}
\definecolor{r1}{HTML}{FFFFFF}
\definecolor{r2}{HTML}{D9D9D9}
\definecolor{r3}{HTML}{A6A6A6}
\definecolor{r4}{HTML}{6E6E6E}
\definecolor{r5}{HTML}{333333}
\node[ttl] at (-0.55,1.00) {(a) Sequential search};
\coordinate (a0) at (0.00,0.00);
\coordinate (a1) at (1.24,0.00);
\coordinate (a2) at (2.47,0.00);
\coordinate (a3) at (3.71,0.00);
\coordinate (a4) at (4.94,0.00);
\coordinate (a5) at (6.18,0.00);
\coordinate (a6) at (7.41,0.00);
\node[ends,img0] (an0) at (a0) {};
\node[ends,img6] (an6) at (a6) {};
\node[lab,below=1pt of an0.south,anchor=north] {Start};
\node[lab,below=1pt of an6.south,anchor=north] {Goal};
\node[skl,img1] (an1) at (a1) {};
\node[lab,below=1pt of an1.south,anchor=north] {Move};
\node[bdg,fill=r1,text=black,xshift=1pt,yshift=1pt] at (an1.north east) {1};
\node[skl,img2] (an2) at (a2) {};
\node[lab,below=1pt of an2.south,anchor=north] {Push};
\node[bdg,fill=r2,text=black,xshift=1pt,yshift=1pt] at (an2.north east) {2};
\node[skl,img3] (an3) at (a3) {};
\node[lab,below=1pt of an3.south,anchor=north] {Move};
\node[bdg,fill=r3,text=black,xshift=1pt,yshift=1pt] at (an3.north east) {3};
\node[skl,img4] (an4) at (a4) {};
\node[lab,below=1pt of an4.south,anchor=north] {Pick};
\node[bdg,fill=r4,text=white,xshift=1pt,yshift=1pt] at (an4.north east) {4};
\node[skl,img5] (an5) at (a5) {};
\node[lab,below=1pt of an5.south,anchor=north] {Place};
\node[bdg,fill=r5,text=white,xshift=1pt,yshift=1pt] at (an5.north east) {5};
\draw[arr] (an0) -- (an1);
\draw[arr] (an1) -- (an2);
\draw[arr] (an2) -- (an3);
\draw[arr] (an3) -- (an4);
\draw[arr] (an4) -- (an5);
\draw[arr] (an5) -- (an6);
\node[rectangle,rounded corners=0.6pt,draw=black,line width=0.6pt,minimum size=2mm,inner sep=0pt] at (5.75,1.00) {};
\node[lab,anchor=west] at (5.9,1.00) {Skill};
\node[ttl] at (-0.55,-1.35) {(b) Non-sequential search};
\coordinate (b0) at (0.00,-2.35);
\coordinate (b1) at (1.24,-2.21);
\coordinate (b2) at (2.47,-2.49);
\coordinate (b3) at (3.71,-2.21);
\coordinate (b4) at (4.94,-2.49);
\coordinate (b5) at (6.18,-2.21);
\coordinate (b6) at (7.41,-2.35);
\node[ends,img0] (bn0) at (b0) {};
\node[ends,img6] (bn6) at (b6) {};
\node[lab,below=1pt of bn0.south,anchor=north] {Start};
\node[lab,below=1pt of bn6.south,anchor=north] {Goal};
\node[con,img1] (bn1) at (b1) {};
\node[lab,below=1pt of bn1.south,anchor=north] {Move};
\node[bdg,fill=r2,text=black,xshift=1pt,yshift=1pt] at (bn1.north east) {2};
\node[gen,img2] (bn2) at (b2) {};
\node[lab,below=1pt of bn2.south,anchor=north] {Push};
\node[bdg,fill=r1,text=black,xshift=2pt,yshift=2pt] at (bn2.45) {1};
\node[con,img3] (bn3) at (b3) {};
\node[lab,below=1pt of bn3.south,anchor=north] {Move};
\node[bdg,fill=r2,text=black,xshift=1pt,yshift=1pt] at (bn3.north east) {2};
\node[gen,img4] (bn4) at (b4) {};
\node[lab,below=1pt of bn4.south,anchor=north] {Pick};
\node[bdg,fill=r1,text=black,xshift=2pt,yshift=2pt] at (bn4.45) {1};
\node[con,img5] (bn5) at (b5) {};
\node[lab,below=1pt of bn5.south,anchor=north] {Place};
\node[bdg,fill=r2,text=black,xshift=1pt,yshift=1pt] at (bn5.north east) {2};
\draw[lnk] (bn0) -- (bn1);
\draw[lnk] (bn1) -- (bn2);
\draw[lnk] (bn2) -- (bn3);
\draw[lnk] (bn3) -- (bn4);
\draw[lnk] (bn4) -- (bn5);
\draw[lnk] (bn5) -- (bn6);
\node[circle,fill=cgen,minimum size=2.1mm,inner sep=0pt] at (4.55,-1.35) {};
\node[lab,anchor=west] at (4.7,-1.35) {Generator};
\node[rectangle,rounded corners=0.6pt,fill=ccon,minimum size=2mm,inner sep=0pt] at (6.25,-1.35) {};
\node[lab,anchor=west] at (6.4,-1.35) {Connector};
\node[ttl] at (-0.55,-3.70) {(c) Earliest round in which each skill can be evaluated};
\node[bar,fill=cskl] at (1.24,-4.13) {Move};
\node[bar,fill=cskl] at (2.47,-4.13) {Push};
\node[bar,fill=cskl] at (3.71,-4.13) {Move};
\node[bar,fill=cskl] at (4.94,-4.13) {Pick};
\node[bar,fill=cskl] at (6.18,-4.13) {Place};
\node[tl,anchor=east] at (0.56,-4.13) {(a)};
\draw[black!25,line width=0.4pt] (-0.55,-4.35) -- (6.79,-4.35);
\node[bar,fill=cgen] at (1.24,-4.57) {Push};
\node[bar,fill=cgen] at (1.24,-4.89) {Pick};
\node[bar,fill=ccon,text=white] at (2.47,-4.57) {Move};
\node[bar,fill=ccon,text=white] at (2.47,-4.89) {Move};
\node[bar,fill=ccon,text=white] at (2.47,-5.21) {Place};
\node[tl,anchor=east] at (0.56,-4.89) {(b)};
\node[tl,anchor=west,text=black!70] at (3.21,-4.89) {all five skills within two rounds};
\draw[line width=0.5pt,-{Stealth[length=1.3mm]}] (0.62,-5.43) -- (7.09,-5.43) node[tl,anchor=west] {time};
\draw[line width=0.5pt] (0.62,-5.43) -- (0.62,-5.37);
\node[tl,anchor=north] at (1.24,-5.46) {round 1};
\draw[line width=0.5pt] (1.85,-5.43) -- (1.85,-5.37);
\node[tl,anchor=north] at (2.47,-5.46) {round 2};
\draw[line width=0.5pt] (3.09,-5.43) -- (3.09,-5.37);
\node[tl,anchor=north] at (3.71,-5.46) {round 3};
\draw[line width=0.5pt] (4.32,-5.43) -- (4.32,-5.37);
\node[tl,anchor=north] at (4.94,-5.46) {round 4};
\draw[line width=0.5pt] (5.56,-5.43) -- (5.56,-5.37);
\node[tl,anchor=north] at (6.18,-5.46) {round 5};
\draw[line width=0.5pt] (6.79,-5.43) -- (6.79,-5.37);
\end{tikzpicture}
\caption{One plan of five skills under two searches: the robot pushes a cup aside on the shelf, picks a can from the table, and places it at the goal (green). Numbers give the earliest round in which a skill can be evaluated. (a) A sequential search applies each skill from the end state of the previous one. (b) In a mosaic graph, generators that start from sampled states can be evaluated together, and connectors then link them. (c) With enough workers, five rounds become two.}
\label{fig:dependencies}
\end{figure}

%% file: sections/related.tex
\section{Related Work}
\label{sec:related}

We organize related work into four areas: simulation-backed skill planning, parallel heuristic and lazy search, parallel sampling and GPU-batched planning, and language-model and agentic planners.

\textbf{Skill-based planning with simulation.} Planning long-horizon manipulation with skills often relies on symbolic precondition and effect abstractions~\cite{garrett2021integrated} or sequential skill composition~\cite{sutton1999options,konidaris2009skillchaining}, whereas simulation-backed planners query physics to predict contact-rich interactions, sometimes alongside cheaper geometric models~\cite{saleem2020selective,saxena2021manipulation}. Advances in real-time digital-twin tracking and agentic real-to-sim scene construction~\cite{abouchakra2026realissim,chen2026agenticreal2sim,li2026agenticrsr} are making such physics models increasingly fast and practical to build and update from physical observations. Learned feasibility, effect, and generative skill models accelerate search~\cite{wang2021learning,liang2022search,agia2023stap,yang2023piginet,mishra2024generative}, though they typically assume a supplied plan skeleton or omit simulator verification. \mosaic{}~\cite{mosaic} instead searches non-sequentially over simulator-evaluated skills without a fixed skeleton, and \lmosaic{}~\cite{lazymosaic} reduces simulator queries using a learned skill-effect model in the spirit of lazy search~\cite{bohlin2000lazyprm,dellin2016lazysp,mandalika2019gls}. Both planners are serial, however, finishing each evaluation before starting the next. \fmosaic{} retains their non-sequential search and changes how it is computed.

\textbf{Parallel heuristic and lazy search.} When expansions or edge evaluations are slow, PA*SE~\cite{phillips2014pase}, ePA*SE~\cite{mukherjee2022epase}, and GePA*SE~\cite{mukherjee2023gepase} parallelize best-first search using independence checks to preserve a bound on solution cost, while PACHS~\cite{yang2025pachs} runs parallel heuristic search as inference for actor-critic models. Since these searches reach states only along paths from the start, their plans have span equal to plan length, meaning each step along a plan still waits for earlier ones (Sec.~\ref{sec:dependencies}). By contrast, MPLP~\cite{mukherjee2022mplp} runs lazy weighted A* asynchronously with parallel edge evaluations, assuming that a state's successors can be generated without evaluating the connecting edge. That assumption breaks for skills, whose end states are known only after evaluation and whose certification can alter predicted states and invalidate dependent proposals. \fmosaic{} targets feasible plans without a cost bound, so that no evaluation order is prescribed and an evaluation waits only for states that do not yet exist. Its parallelism thus comes from the structure of the search itself rather than from an independence check applied to a sequential one.

\textbf{Parallel sampling, GPU simulation, and batched inference.} Classical multi-query roadmaps~\cite{kavraki1996probabilistic} parallelize naturally because samples are drawn independently and connections join known configurations~\cite{amato1999probabilistic}, and recent vectorized CPU~\cite{thomason2024vamp} and GPU~\cite{sundaralingam2023curobo,huang2025prrtc} motion planners accelerate single-query geometric planning by orders of magnitude. Independently sampled generators in non-sequential skill-centric search share this sampling independence, except each sample is a skill whose physical outcome must be evaluated and the graph is built online for a single query. GPU-parallelized simulators~\cite{tao2024maniskill3,Genesis} step many environments in lockstep on one device, whereas our worker pool schedules asynchronous, variable-duration skill evaluations combining CPU motion planning with learned policies. For task and motion planning, cuTAMP~\cite{shen2025differentiablegpuparallelizedtaskmotion} and cross-entropy TAMP~\cite{matoses2026crossentropy} parallelize continuous optimization and physics rollouts over candidate skeletons, while STAMP~\cite{lee2025stamp} uses differentiable physics and variational inference to jointly optimize relaxed discrete and continuous variables. \fmosaic{} instead parallelizes discrete-continuous skill search across a CPU worker pool while using centralized GPU batching for its learned world model, akin to centralized inference in distributed reinforcement learning~\cite{espeholt2020seedrl}.

\textbf{Language-model and agentic planners.} Recent work applies language and vision-language models to manipulation by proposing subgoals or constraints for a classical solver~\cite{chen2024autotamp,yang2025vlmtamp,kumar2026owltamp}, by synthesizing and refining reusable programs or skill computation graphs offline in simulation~\cite{merler2026coding,chen2026gap}, or by running agents online through interleaved reasoning, code, and tool calls~\cite{yao2023react,mishra2026tampagent,jia2026agp,bagherieh2026amp}. Online agents need not search sequentially in principle and can dispatch batches of simulator calls in one turn. However, when each simulator call must start from an already-reached state, dependent skills are still simulated in sequence, and every round of tool calls waits on a model response. How much parallelism an online agent realizes in practice is an empirical question, which we measure across two tool-calling agents sharing \fmosaic{}'s worker pool (Sec.~\ref{sec:experiments}).

Across these lines of work, existing parallel planners either inherit sequential depth from start-rooted search, assume successor states are known before edge evaluation, or rely on fixed task skeletons, differentiable relaxations, or offline synthesis. \fmosaic{} instead exploits the low span of non-sequential skill-centric search to parallelize both physics simulation and lazy certification online.

%% file: sections/method.tex
\newtheorem{mydef}{Definition}
\newtheorem{obs}{Observation}
\newtheorem{prop}{Proposition}

\section{Method}
\label{sec:method}

In this section we briefly review \mosaic{} and \lmosaic{} (Sec.~\ref{sec:prelim}), characterize which skill evaluations of a non-sequential search must wait for one another (Sec.~\ref{sec:dependencies}), and present \fmosaic{} (Sec.~\ref{sec:parallel}).

\subsection{Background}
\label{sec:prelim}

\textbf{World states, skills, and behaviors.} Let $\mathcal{X} = \mathcal{Q}_{\mathcal{R}} \times \mathcal{Q}_{\mathcal{O}_1} \times \dots \times \mathcal{Q}_{\mathcal{O}_k}$ be the space of \emph{world states}, the product of the robot configuration space and the configuration spaces $\mathcal{Q}_{\mathcal{O}_i} \subseteq SE(3)$ of the $k$ movable objects. A \emph{trajectory} is a mapping $\ve{\tau}: [0,1] \rightarrow \mathcal{X}$ with \emph{source state} $\ve{\tau}(0)$ and \emph{end state} $\ve{\tau}(1)$. A \emph{parameterized skill} $\sigma = (\pi_\sigma, \Theta_\sigma)$ is a policy $\pi_\sigma$ with a parameter space $\Theta_\sigma$, and applying it with $\theta \in \Theta_\sigma$ from a world state produces a trajectory, which we call a \emph{behavior}. A \emph{world model} returns or predicts the outcome of a skill, given its parameters and source state, or reports that the skill fails. The \emph{skill library} $\Sigma = \mathcal{G} \cup \mathcal{C}$ consists of \emph{generators} $\mathcal{G}$, which produce a behavior without a prescribed target, and \emph{connectors} $\mathcal{C}$, which are asked for a behavior from a prescribed source state to a prescribed target state or to the goal. Given a start state $x_{\mathrm{start}} \in \mathcal{X}$ and a goal condition $\xi_{\mathrm{goal}}: \mathcal{X} \rightarrow \{0,1\}$, we seek a \emph{plan}, a sequence of behaviors $\Pi = (\ve{\tau}_1, \dots, \ve{\tau}_L)$ with $\ve{\tau}_1(0) = x_{\mathrm{start}}$, $\ve{\tau}_i(1) = \ve{\tau}_{i+1}(0)$, and $\xi_{\mathrm{goal}}(\ve{\tau}_L(1)) = 1$~\cite{mosaic}.

\textbf{\mosaic{}}~\cite{mosaic} builds a weighted directed multigraph, the \emph{mosaic graph}. Its vertices are generator behaviors $(\sigma, \theta, \ve{\tau})$. The source state of a generator is either \emph{sampled}, and thus known before any skill is evaluated, or it is the end state of an existing vertex, in which case the generator is an \emph{extension} of that vertex. Its edges are connector behaviors $(\sigma, \theta, u, v, \ve{\tau})$ from the end state of a vertex $u$ to the source state of a vertex $v$, or to a state that satisfies $\xi_{\mathrm{goal}}$. A connector that stops short of its target and is valid produces no edge to $v$ and instead enters the graph as a new vertex that starts at the end state of $u$, which we call a \emph{partial connector}. An \emph{evaluation} is one query to the high-fidelity world model $M_{\mathrm{expensive}}$ (e.g., a physics simulator), and only behaviors that it returns enter the graph. An \emph{oracle} $O$ chooses each skill, whose parameters and connector endpoints are then sampled, until the graph contains a path from $x_{\mathrm{start}}$ to the goal.

\textbf{\lmosaic{}}~\cite{lazymosaic} adds a cheap learned skill-effect world model $M_{\mathrm{cheap}}$ that predicts whether a skill succeeds and the end state $\hat{x}$ it reaches. A \emph{proposal} $\rho = (\sigma, \theta, \hat{x})$ is a skill with its prediction. Evaluated behaviors form the \emph{certified graph} $\gcert$, proposals form the \emph{optimistic graph} $\gopt$, and a start-to-goal path in $G = \gcert \cup \gopt$ is a \emph{candidate plan}. To \emph{certify} a proposal is to evaluate it with $M_{\mathrm{expensive}}$ and, on success, to move its realized behavior to $\gcert$. A proposal is \emph{eligible} once every proposal it depends on is certified, including the target generator for an ordinary connector so that its endpoints are no longer predictions (partial-connector proposals need not wait for their target). \lmosaic{} certifies the eligible proposals of the cheapest candidate plan one at a time and returns only paths in $\gcert$. Both planners are \emph{serial}: each evaluation finishes before the next one starts.

\subsection{Why Non-Sequential Search Parallelizes}
\label{sec:dependencies}

Evaluations dominate the planning time of both planners~\cite{lazymosaic}, so how much of a search can run in parallel is determined by which evaluations must wait for which.

\begin{mydef}
\label{def:span}
An evaluation \textbf{depends} on an earlier one if its source or target state was produced by, or waits on, that earlier evaluation. The \textbf{span} $s(\Pi)$ of a plan $\Pi$ returned by a search is the number of evaluations on the longest chain of dependent evaluations that ends at a skill of $\Pi$.
\end{mydef}

The evaluations on one chain must run one after another. Even with unlimited workers, finding $\Pi$ therefore requires at least $s(\Pi)$ evaluations in sequence. Span measures the depth of dependencies, not the cost of an evaluation or the effort of the search. For example, a Pick starting from the end state of a Push depends on that Push, forming a chain of two evaluations, whereas a Pick starting from a sampled state depends on nothing and can run alongside the Push. This motivates our central hypothesis, that the span of a planner's plans limits how much added workers lower its planning time (Sec.~\ref{sec:experiments}).

To bound the span in a mosaic graph, we assign every vertex $g$ an \emph{extension depth} $d_g$. We set $d_g = 0$ if the source state of $g$ is sampled or is $x_{\mathrm{start}}$, $d_g = 1 + d_{g'}$ if $g$ is an extension of $g'$, and $d_g = 1 + \max(d_u, d_v)$ if $g$ is a partial connector from $u$ aimed at $v$, since its evaluation used states of both (or $d_g = 1 + d_u$ if aimed at a sampled target). For a plan $\Pi$ we write $d = \max_g d_g$ over the vertices of $\Pi$.

\begin{obs}
\label{obs:span}
(i) A plan of $L$ skills found by a sequential search, which applies every skill from $x_{\mathrm{start}}$ or from the end state of an earlier skill, has span $L$. (ii) A plan in a mosaic graph has span at most $2 + d$, where $d$ is the largest extension depth among its vertices, partial connectors included. In particular, if all its vertices are generators with sampled source states (no extensions or partial connectors), its span is at most $2$, whatever its length.
\end{obs}

\begin{IEEEproof}
(i) Skill $k$ starts from the end state of skill $k-1$, so the $L$ evaluations form one chain. (ii) By induction on $d_g$, the longest chain that ends at a vertex $g$ has $1 + d_g$ evaluations. A generator with a sampled source state depends on no evaluation, an extension depends only on the vertex it extends, and a partial connector was evaluated as a connector from $u$ toward $v$ (or toward a sampled target), so its evaluation depended only on $u$ and $v$ (or only on $u$). A connector from $u$ to $v$ depends only on those two vertices, so it follows whichever finishes later and the longest chain ending at it has at most $2 + \max(d_u, d_v) \le 2 + d$ evaluations. No evaluation depends on a connector that reaches its target, since no later evaluation starts from or aims at a state it produces.
\end{IEEEproof}

Additional workers therefore add only breadth to a sequential search, whereas in a non-sequential search they can advance every part of a plan at once. In Fig.~\ref{fig:dependencies}, the five-skill plan (Move, Push, Move, Pick, Place) takes five rounds in a sequential search. In the mosaic graph, the generators Push and Pick have sampled source states and are evaluated together in the first round, and the three connectors follow in the second, so the span is $2$. Extending a vertex trades this parallelism for guidance, and a plan built only by extensions is a sequential one. The span nevertheless stays small on average, as long as extensions are not systematically chained.

\begin{prop}[Expected logarithmic span]
\label{prop:logspan}
Consider a mosaic graph with at most $m$ generators and no partial connectors. Suppose that each generator after the first (which starts from a sampled state or $x_{\mathrm{start}}$) is, independently, an extension with probability $0 < p < 1$ and has a sampled source state otherwise, and that the vertex an extension extends is chosen independently of these events. Then every plan $\Pi$ in the graph satisfies $s(\Pi) \le 2 + d^{\ast}$, where $d^{\ast}$ is the largest extension depth in the graph and
\begin{equation}
\label{eq:logspan}
\mathbb{E}[d^{\ast}] \;\le\; \log_{1/p}(m) + \frac{1}{1-p}.
\end{equation}
\end{prop}

\begin{IEEEproof}
Number the generators in the order they enter the graph, and let $d_i$ be the extension depth of generator $i$ (with $d_1 = 0$). Condition on the parent choices, which by assumption are independent of whether each generator is an extension. For a single generator $i$, having $d_i \ge k$ means that generator $i$ is an extension, the vertex it extends is an extension, and so on $k$ times. These are $k$ distinct generators, each independently an extension with probability $p$, so $\Pr[d_i \ge k] \le p^k$. A union bound over at most $m$ generators gives $\Pr[d^{\ast} \ge k] \le \min(1, m p^k)$. By the tail-sum identity, $\mathbb{E}[d^{\ast}] = \sum_{k \ge 1} \Pr[d^{\ast} \ge k]$. Splitting this sum at the first integer $k_0 = \lceil \log_{1/p}(m) \rceil$ where $m p^{k_0} \le 1$ (so $k_0 < \log_{1/p}(m) + 1$) and bounding the first $k_0$ terms by $1$ and the rest by $m p^k$ gives:
\begin{align*}
\mathbb{E}[d^{\ast}]
&\le k_0 + \sum_{k > k_0} m p^k = k_0 + \frac{(m p^{k_0})\, p}{1 - p} \\
&\le k_0 + \frac{p}{1 - p} < \log_{1/p}(m) + 1 + \frac{p}{1 - p} \\
&= \log_{1/p}(m) + \frac{1}{1 - p}.
\end{align*}
Since every vertex of any plan $\Pi$ lies in the graph, its maximum extension depth satisfies $d \le d^{\ast}$, so Obs.~\ref{obs:span}(ii) gives $s(\Pi) \le 2 + d^{\ast}$.
\end{IEEEproof}

The bound depends on graph size rather than plan length and holds regardless of how a plan is selected, since $d^{\ast}$ maximizes over the whole graph. Choosing which vertex to extend must be independent of which earlier vertices are extensions, rather than favoring deep ones (always extending the deepest vertex yields $d^{\ast}$ linear in $m$). In addition, Prop.~\ref{prop:logspan} omits partial connectors, which arise from physics rather than the search's choice and depend on both vertices they attempted to link. Appendix~\ref{app:expected} extends the logarithmic bound to graphs with partial connectors when they are not too frequent, and we measure span directly on our implemented planner in Sec.~\ref{sec:experiments}.

Deciding when an evaluation can start is also immediate in \mosaic{}, since its source and target states are either sampled or taken from existing vertices, and new results only add vertices or edges without altering existing ones. Because \mosaic{} prescribes no expansion order, results can be merged in any arrival order, making an evaluation wait only for states that do not yet exist (formalized in Appendix~\ref{app:properties}).

\subsection{\fmosaic{}}
\label{sec:parallel}

\input{sections/algorithms}

\fmosaic{} keeps the graph, the oracle, and the samplers of \mosaic{} and \lmosaic{}, but avoids evaluating one skill at a time by separating the search from the evaluations. A single \emph{planner process} owns the graph and decides what to compute next, and a pool $\pool$ of $N$ \emph{workers} carries out the computation as \emph{jobs} (Alg.~\ref{alg:fast-mosaic}).

\textbf{Parallelizing \mosaic{}.} Without $M_{\mathrm{cheap}}$ (lines in black, \fmosaic{} w/o $M_{\mathrm{cheap}}$), $\gopt$ stays empty and $\gcert$ is the mosaic graph. The planner process repeatedly merges the results of finished jobs into the graph (\textsc{Merge}, Lines~\ref{fm:collect} and~\ref{fm:add}), returns if the graph contains a path to the goal (Line~\ref{fm:return}), and hands a new job to every idle worker (Line~\ref{fm:grow}). In \textsc{NextJob}, the oracle chooses a skill from the current graph (Line~\ref{fm:choose}), and the worker samples its parameters and, for a connector, the two vertices to link by the rules of \mosaic{}, so that sampling runs in parallel as well (Line~\ref{fm:submitcall}). The worker avoids linking two vertices that another worker is already linking, which saves evaluations but is not needed for correctness. By Sec.~\ref{sec:dependencies}, this asynchronous loop needs no test before handing out a job or merging a result, and a late result only delays what the oracle learns from it. Only the planner process modifies the graph, which keeps the graph consistent without locking and leaves graph maintenance as the one serial part of the planner. Since results arrive in an order that depends on timing, two runs with the same random seed may return different plans.

\textbf{Parallelizing \lmosaic{}.} With $M_{\mathrm{cheap}}$ (lines in teal), evaluations certify proposals, so parallelizing the planner certifies multiple proposals concurrently. Because a cheap-model prediction can fail or shift the realized end state, a proposal starting from a \emph{predicted} state becomes eligible only after its predecessor is certified (whereas a sampled-state generator is eligible immediately), and \fmosaic{} checks at merge time that the proposal is still unchanged (Line~\ref{fm:certify}). Speculative evaluation from predicted states removes waiting but risks discarded work whenever realized states diverge; \fmosaic{} waits so every evaluation starts from a \emph{realized} state (compared against a Speculative variant in Sec.~\ref{sec:experiments}).

Obs.~\ref{obs:span} carries over to certification: certifying the uncertified proposals of a candidate plan takes at least as many rounds as its remaining span (and that many suffice with enough workers when predictions hold, see Appendix~\ref{app:lazy}), whereas in a graph whose states are known in advance all edges of a path can be evaluated in one round~\cite{mukherjee2022mplp}. Because one plan occupies only as many workers as it has eligible proposals, \fmosaic{} also certifies alternative candidate plans in parallel. \textsc{NextJob} selects up to $N$ candidate plans (Line~\ref{fm:handout}) and cycles through them, cheapest first, handing out eligible proposals not already in flight (Lines~\ref{fm:next} and~\ref{fm:submitcheck}). Otherwise, the worker grows $\gopt$ by sampling $K$ parameter sets for the skill chosen by the oracle and predicting their outcomes with $M_{\mathrm{cheap}}$ (Line~\ref{fm:submitbatch}). \lmosaic{}'s stall and random-certification rules~\cite{lazymosaic} (periodically certifying eligible proposals when optimistic search stalls or at random) submit evaluations through the same \textsc{Evaluate} jobs (omitted from Alg.~\ref{alg:fast-mosaic} along with re-prediction of nonmatching dependents, Appendix~\ref{app:proposal-scheduling}).

\textbf{Selecting candidate plans.} \textsc{DisjointPaths} greedily visits vertices of $G$ on a goal path by cheapest candidate-plan cost (Lines~\ref{dp:proc}--\ref{dp:ret}), collecting for each plan the set $D$ of its uncertified proposals and their uncertified ancestors (Line~\ref{dp:need}), and keeping the plan only if $D$ is disjoint from earlier plans (Line~\ref{dp:disjoint}). Checking ancestors matters because two edge-disjoint plans can still depend on a shared uncertified ancestor (e.g., an extended generator off the path), whose failure would invalidate both; disjoint $D$ keeps evaluations on other plans usable. The selection is cached and reused until $G$ changes (Appendix~\ref{app:proposal-scheduling}).

\textbf{Shared batched world-model server.} Workers hold separate copies of the skills and simulator, whereas replicating $M_{\mathrm{cheap}}$ per worker would make GPU memory rather than CPU cores the limit on $N$. \fmosaic{} therefore runs one $M_{\mathrm{cheap}}$ server process per GPU, concatenating pending worker requests into a single inference without a batch barrier (Sec.~\ref{sec:sim-results}, Appendix~\ref{app:model-sharing}).

\textbf{Merging and guarantees.} \textsc{Merge} inserts returned kept proposals whose endpoints remain live into $\gopt$ (Line~\ref{fm:insert}). Because certification can alter or remove proposals in flight, a finished \textsc{Evaluate} result enters \textsc{Certify}~\cite{lazymosaic} only if the proposal is still uncertified in $\gopt$ with the same evaluated endpoints, and is discarded otherwise (Line~\ref{fm:certify}). On success, \textsc{Certify} moves the behavior to $\gcert$, rebinds matching dependents to the realized end state (making them eligible once their other dependencies are certified), and removes nonmatching ones. On failure, it removes the proposal and its dependents from $\gopt$. Because \fmosaic{} returns only paths in $\gcert$ whose skills were evaluated by $M_{\mathrm{expensive}}$ from realized states, it inherits the simulator soundness of \mosaic{} and \lmosaic{} for any worker count and arrival order. We prove soundness and state the conditions under which probabilistic completeness carries over from the serial planners in Appendix~\ref{app:guarantees}.

\begin{figure*}[t]
\centering
\begin{tikzpicture}[inner sep=0pt, outer sep=0pt]
  \def\simw{0.278\textwidth}
  \def\simh{0.156375\textwidth}
  \node[anchor=north west] (tl) at (0,0)
    {\includegraphics[width=\simw]{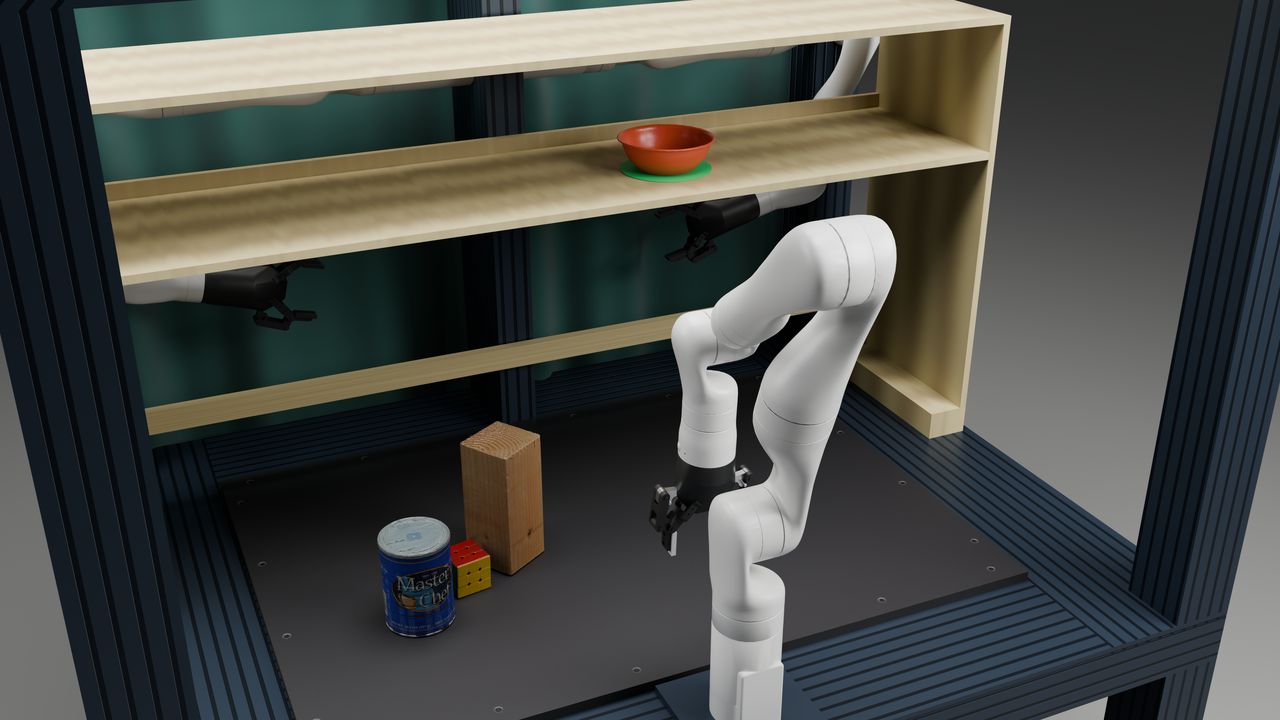}};
  \node[anchor=north west] (tr) at ([xshift=3pt]tl.north east)
    {\includegraphics[width=\simw]{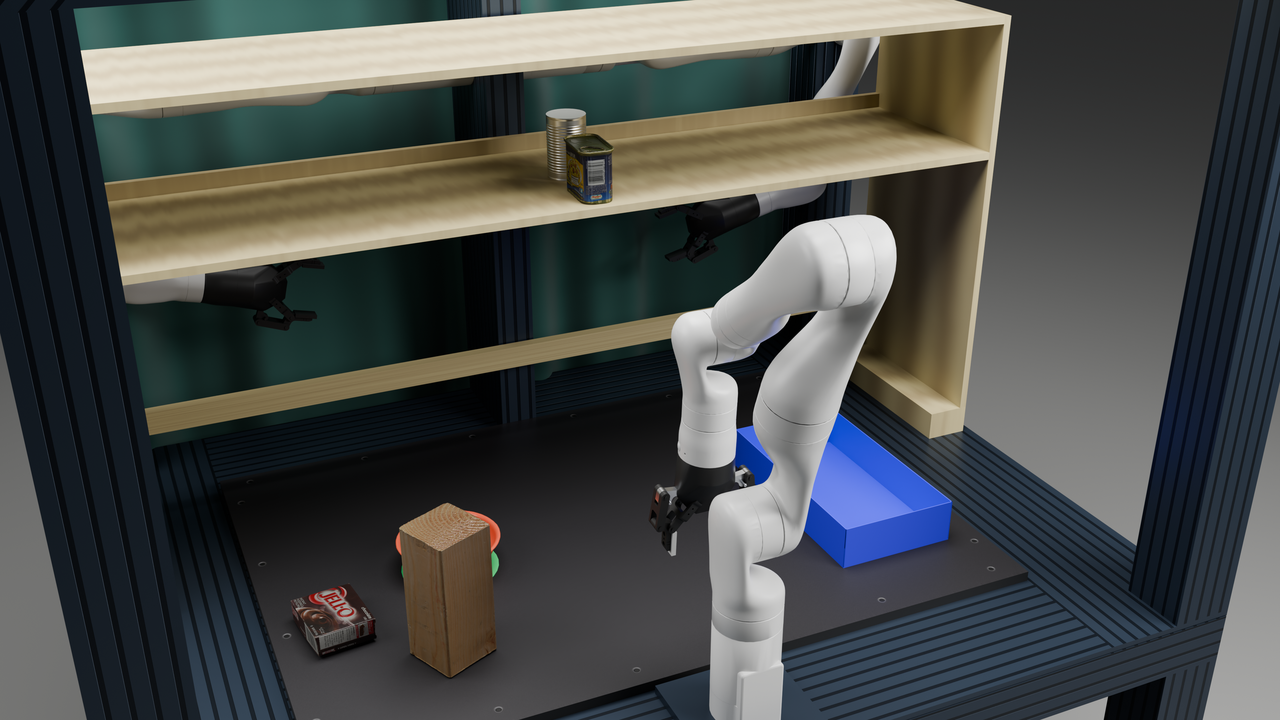}};
  \node[anchor=north west] (bl) at ([yshift=-3pt]tl.south west)
    {\includegraphics[width=\simw]{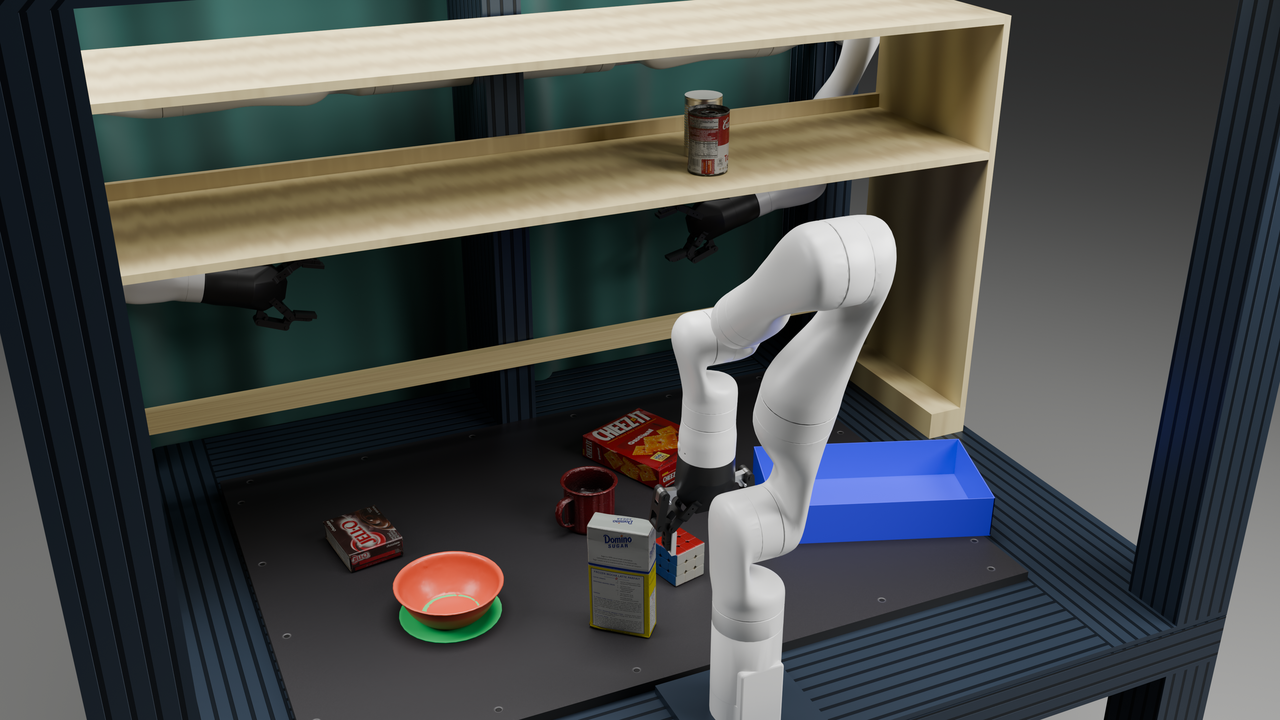}};
  \node[anchor=north west] (br) at ([xshift=3pt]bl.north east)
    {\includegraphics[width=\simw]{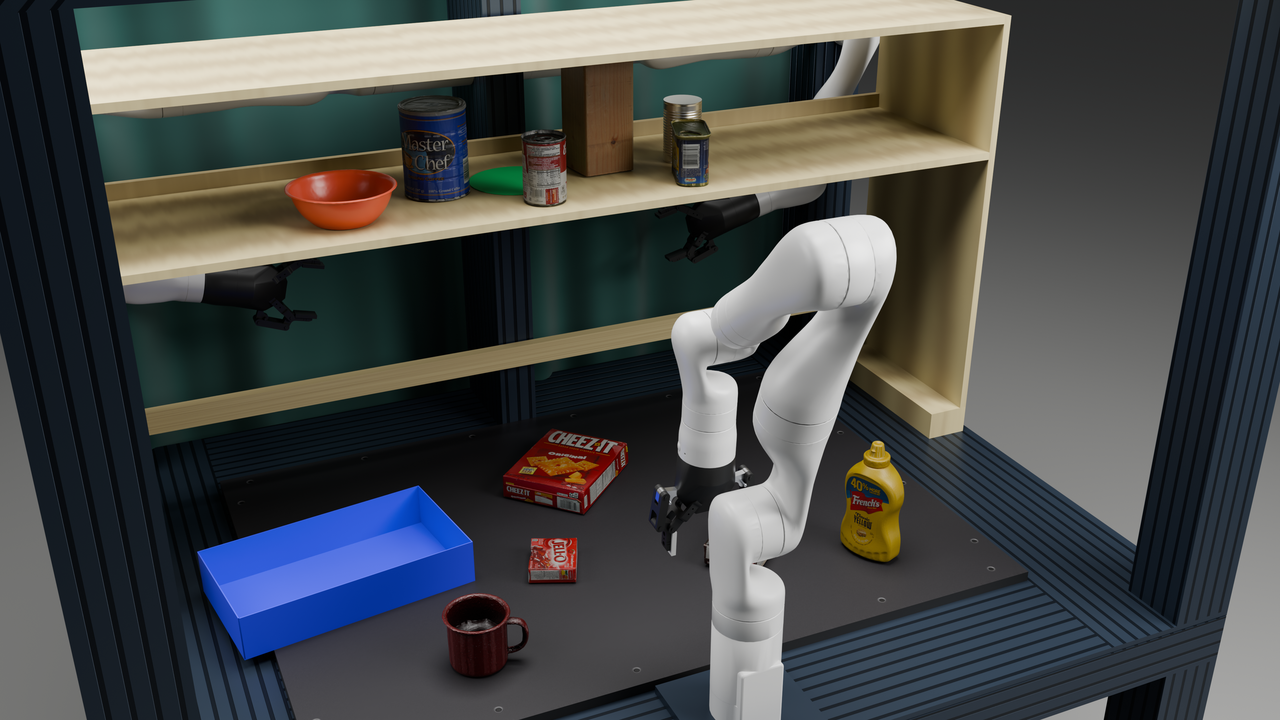}};
  \node[anchor=north west] (real) at ([xshift=6pt]tr.north east)
    {\includegraphics[height=\dimexpr 2\dimexpr\simh\relax + 3pt\relax]{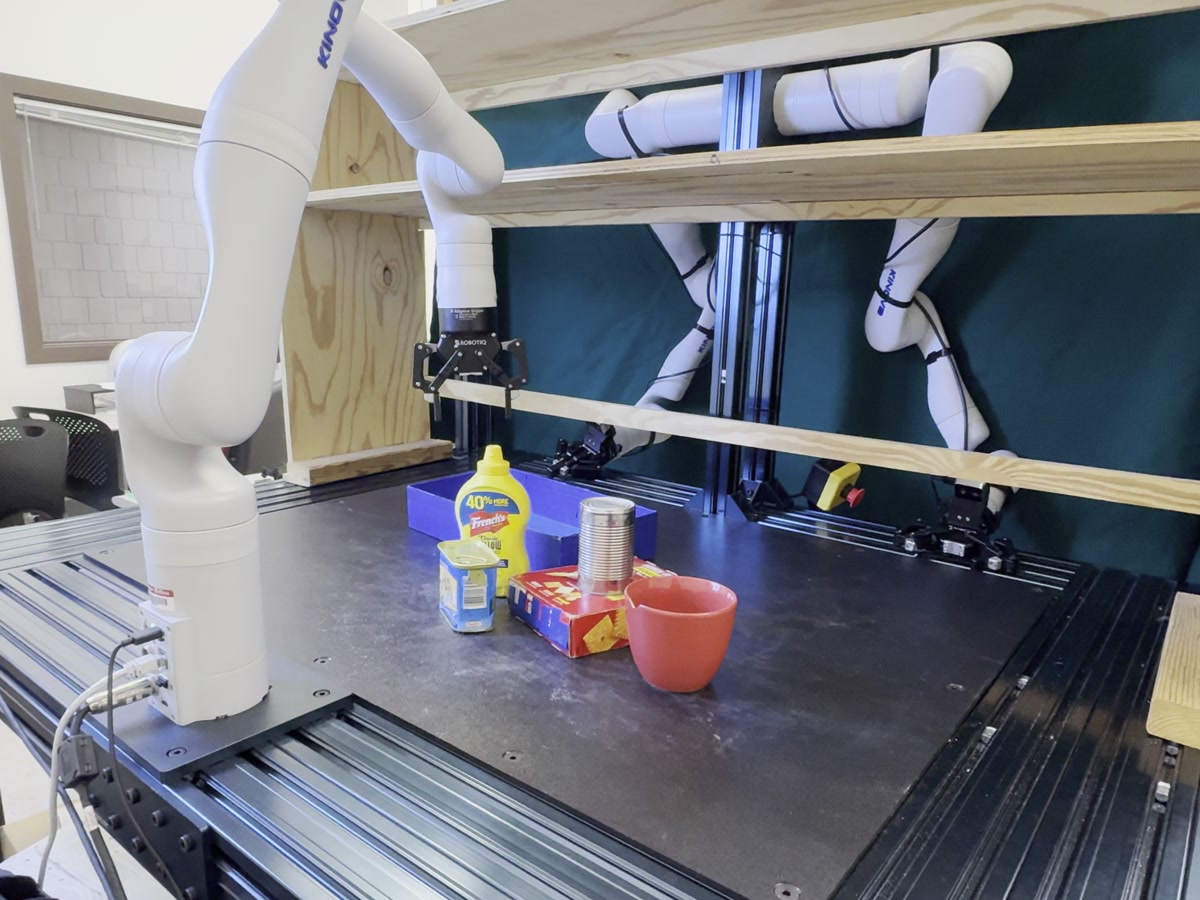}};
  \foreach \nd/\lbl in {tl/4 objects, tr/6 objects, bl/9 objects, br/12 objects} {
    \node[anchor=north east, xshift=-3pt, yshift=-3pt, fill=black, fill opacity=0.62,
          text opacity=1, text=white, font=\scriptsize\sffamily,
          inner xsep=3.5pt, inner ysep=1.8pt, rounded corners=1.5pt]
      at (\nd.north east) {\lbl};
  }
  \path (bl.south west) -- (br.south east)
    node[midway, below=4pt, font=\footnotesize] {(a) Simulated layouts};
  \node[below=4pt, font=\footnotesize] at (real.south) {(b) Physical robot};
\end{tikzpicture}
\caption{(a)~Representative simulated layouts with 4, 6, 9, and 12 movable objects across the table and shelf. (b)~An online planning and replanning trial on the physical 7-DoF Kinova Gen3 arm.}
\label{fig:scenes}
\end{figure*}

%% file: sections/algorithms.tex

\definecolor{lazyonly}{RGB}{0,128,128}
\providecommand{\lazy}[1]{{\color{lazyonly}#1}}

\SetKwFunction{ChooseSkill}{ChooseSkill}
\SetKwFunction{SampleAndEvaluate}{SampleAndEvaluate}
\SetKwFunction{Submit}{Submit}
\SetKwFunction{Collect}{Collect}
\SetKwFunction{Certify}{Certify}
\SetKwFunction{DisjointPaths}{DisjointPaths}
\SetKwFunction{Evaluate}{Evaluate}
\SetKwFunction{Propose}{Propose}
\SetKwFunction{NextJob}{NextJob}
\SetKwFunction{Merge}{Merge}
\SetKwProg{Proc}{Procedure}{}{}
\SetKwInput{KwJobs}{Jobs}

\begin{algorithm}[t]
    \scriptsize
    \caption{\fmosaic{}. Lines in \lazy{teal} use $M_{\mathrm{cheap}}$. The other lines alone are \fmosaic{} without $M_{\mathrm{cheap}}$.}
    \label{alg:fast-mosaic}
    \KwIn{$x_{\mathrm{start}}$, $\xi_{\mathrm{goal}}$, skills $\Sigma$, oracle $O$, pool $\pool$ of $N$ workers \newline
          World model $M_{\mathrm{expensive}}$\lazy{, optional $M_{\mathrm{cheap}}$, batch size $K$}}
    \KwJobs{$\SampleAndEvaluate(\sigma)$: sample $\theta$ (and endpoints from $G$), run $M_{\mathrm{expensive}}$ \newline
            \lazy{$\Propose(\sigma, K)$: sample $\theta_1, \dots, \theta_K$ (and endpoints), predict each with $M_{\mathrm{cheap}}$} \newline
            \lazy{$\Evaluate(\rho)$: run $M_{\mathrm{expensive}}$ on $\rho$ from its realized endpoints}}
    \KwOut{Certified path $\Pi$, or failure}
    \vspace{3pt}
    $\gcert \gets \{x_{\mathrm{start}}\}$; $\gopt \gets \emptyset$; $G$ denotes $\gcert \cup \gopt$\label{fm:init}\;
    \While{planning budget remains\label{fm:loop}}{
        \tcp{\color{orange} \scriptsize \FuncSty{Collect} waits only when every worker is busy}
        \lFor{each finished job $j \in \pool.\Collect()$}{$\Merge(j)$\label{fm:collect}}
        \lIf{$\gcert$ has a start-to-goal path $\Pi$}{\KwRet $\Pi$\label{fm:return}}
        \lWhile{$\pool$ has an idle worker}{$\pool.\Submit(\NextJob())$\label{fm:grow}}
    }
    \KwRet failure\;
    \vspace{3pt}
    \Proc{\FuncSty{NextJob}$()$\label{nj:proc}}{
        \lazy{$\mathcal{P} \gets \DisjointPaths(G, N)$}\label{fm:handout}\;
        \lazy{$\rho \gets$ next eligible proposal not in flight, cycling over $\mathcal{P}$}\label{fm:next}\;
        \lIf{\lazy{$\rho$ exists}}{\lazy{\KwRet $\Evaluate(\rho)$}\label{fm:submitcheck}}
        $\sigma \gets O.\ChooseSkill(\Sigma, G)$\label{fm:choose}\;
        \lIf{\lazy{$M_{\mathrm{cheap}}$ is given}}{\lazy{\KwRet $\Propose(\sigma, K)$}\label{fm:submitbatch}}
        \KwRet $\SampleAndEvaluate(\sigma)$\label{fm:submitcall}\;
    }
    \vspace{3pt}
    \Proc{\FuncSty{Merge}$(j)$\label{mg:proc}}{
        \lIf{\lazy{$j$ is $\Propose(\sigma, K)$}}{\lazy{add its kept live proposals to $\gopt$}\label{fm:insert}}
        \tcp{\color{orange} \scriptsize a result for a proposal that changed meanwhile is dropped}
        \lIf{\lazy{$j$ is $\Evaluate(\rho)$ \KwAnd $\rho$ is unchanged}}{\lazy{$\Certify(\rho, j)$}\label{fm:certify}}
        \lIf{$j$ is a successful $\SampleAndEvaluate(\sigma)$}{add its behavior to $\gcert$\label{fm:add}}
    }
    \vspace{3pt}
    \tcp{\color{orange} \scriptsize Returns up to $n$ candidate plans with disjoint uncertified dependencies}
    \Proc{\lazy{\FuncSty{DisjointPaths}$(G, n)$}\label{dp:proc}}{
        \lazy{$\mathcal{P} \gets \emptyset$; $U \gets \emptyset$}\label{dp:init} \tcp*{\color{orange} \scriptsize $U$: proposals already claimed}
        \For{\lazy{vertex $v$ of $G$ on a goal path, by cheapest plan cost}\label{dp:order}}{
            \lazy{$\Pi \gets$ cheapest start-to-goal path through $v$}\label{dp:path}\;
            \lazy{$D \gets$ uncertified proposals on $\Pi$ and those they depend on}\label{dp:need}\;
            \lIf{\lazy{$D \cap U = \emptyset$}}{\lazy{$\mathcal{P} \gets \mathcal{P} \cup \{\Pi\}$; $U \gets U \cup D$}\label{dp:disjoint}}
            \lIf{\lazy{$|\mathcal{P}| = n$}}{\lazy{\textbf{break}}\label{dp:break}}
        }
        \lazy{\KwRet $\mathcal{P}$}\label{dp:ret}\;
    }
\end{algorithm}

%% file: sections/experiments.tex
\section{Experimental Evaluation}
\label{sec:experiments}

We evaluate \fmosaic{} in simulation and on a physical robot to test our central hypothesis (Sec.~\ref{sec:introduction}) through four questions: (1) do plans found in a mosaic graph keep span well below plan length, (2) how does planning time scale with workers and scene clutter, (3) do sequential planners gain less from added workers than non-sequential ones, and (4) does \fmosaic{} outperform parallel baselines and language-model agents while enabling online planning and replanning on hardware?

\begin{figure*}[t]
\centering
\includegraphics[width=\textwidth]{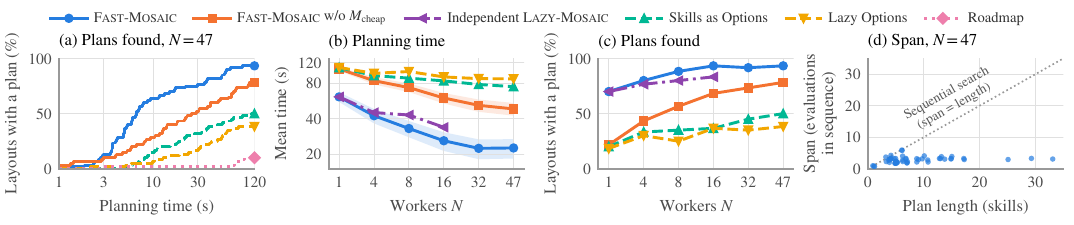}
\caption{Simulation results across the 60 layouts. (a)~Share of layouts with a certified plan vs.\ planning time at $N = 47$. (b)~Mean planning time vs.\ workers $N$ (timeouts count as 120\,s; shaded bands show one standard error). (c)~Share of layouts solved vs.\ $N$. At $N = 1$: serial \lmosaic{} and \mosaic{}; Independent \lmosaic{}: $N$ independent serial runs. (d)~Plan span vs.\ length for \fmosaic{} at $N = 47$; dotted: sequential search (span $=$ length).}
\label{fig:results}
\end{figure*}

\subsection{Experimental Setup}
\label{sec:exp-setup}

\textbf{Benchmark layouts and hardware.} We evaluate on 60 simulated layouts where a 7-DoF Kinova Gen3 arm brings a target object to a table or shelf goal among 3--12 movable objects (Fig.~\ref{fig:scenes}(a)). Every layout is multi-step, requiring enabling interactions such as clearing the goal, start, or path, regrasping, repositioning the target before grasping, or combinations of them (Appendix~\ref{app:layouts}). To measure parallel scaling across a wide range of worker counts without CPU contention, all runs execute one planner at a time on a single workstation (128 CPU threads, 503\,GB RAM, one 24\,GB RTX~4090 GPU) with a 120\,s budget and $N \in \{1, 4, 8, 16, 32, 47\}$ workers, where 47 leaves one of the GPU's 48 CUDA MPS processes for the shared $M_{\mathrm{cheap}}$ server.

\textbf{Skill library and world models.} The library comprises eight skills (four generators and four connectors), using SRMP~\cite{mishani2025srmp} with VAMP~\cite{thomason2024vamp} collision models (and coal fallback) for arm motion: \emph{TopPick} and \emph{SidePick} (geometric antipodal grasp generators split at $45^\circ$ from vertical), \emph{Move} and \emph{Place} (connectors moving the arm or carrying and releasing a held object, retaining partial \emph{Place} connectors when surrounding clutter shifts), and \emph{Push} and \emph{Pull} (closed-loop flow-matching policies~\cite{lipman2023flow}, each providing a generator and a connector). There is no composite pick-and-place or clear-and-grasp skill, so the planner must discover enabling sequences from these primitives (Appendix~\ref{app:skills}). All planners evaluate skills in SAPIEN~\cite{Xiang_2020_SAPIEN} ($M_{\mathrm{expensive}}$). Lazy planners additionally query $M_{\mathrm{cheap}}$~\cite{lazymosaic}, a two-stage Transformer over call and object tokens predicting skill success and end robot and object poses, served from one shared batched GPU process (Appendix~\ref{app:world-models}).

\textbf{Planners and metrics.} We compare eight planners on the shared worker pool (details in Appendix~\ref{app:baselines}). \fmosaic{} and \fmosaic{} w/o $M_{\mathrm{cheap}}$ run at every $N$, with serial \lmosaic{} and \mosaic{} as their $N = 1$ cases. Three parallel search baselines are two sequential skill searches (\emph{Skills as Options}~\cite{sutton1999options} and its lazy variant, \emph{Lazy Options}) and a parallel roadmap (\emph{Parallel PRM}~\cite{amato1999probabilistic}). \emph{Independent \lmosaic{}} runs $N \in \{4, 8, 16\}$ independently seeded serial copies, limited by GPU memory. Finally, two tool-calling language-model agents (\emph{LM Agent} and \emph{LM Agent + $M_{\mathrm{cheap}}$}, Claude Opus~5.5 with adaptive thinking) invoke the same $M_{\mathrm{expensive}}$-backed skills across the same $N$-worker pool and may issue up to $N$ parallel skill calls per batch~\cite{yao2023react,merler2026coding,mishra2026tampagent}. We also include a \emph{Speculative} ablation certifying directly from predicted endpoints~\cite{mukherjee2022mplp}. We record the share of layouts solved within the 120\,s budget as well as within 5\,s and 10\,s, wall-clock planning time (excluding pool startup, with timeouts counted as 120\,s), plan length, and span $s(\Pi)$. Figs.~\ref{fig:results}(b) and~\ref{fig:agent}(b) plot means because medians pin at 120\,s whenever over half of runs time out.

\subsection{Simulation Results}
\label{sec:sim-results}

\begin{figure*}[t]
\centering
\includegraphics[width=\textwidth]{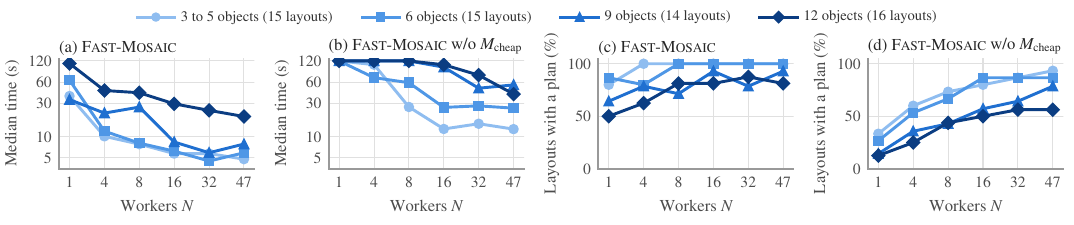}
\caption{Scaling of \fmosaic{} and \fmosaic{} w/o $M_{\mathrm{cheap}}$ with workers $N$, grouped by scene object count, with serial \lmosaic{} and \mosaic{} at $N = 1$. (a,~b)~Median planning time over all layouts in each group. (c,~d)~Share of layouts solved in each group.}
\label{fig:objects}
\end{figure*}

\begin{table}[t]
\caption{Simulation summary across all 60 layouts (120\,s budget, timeouts counted as 120\,s) at $N = 16$ and $N = 47$ workers. At $N = 1$, serial \lmosaic{} solves 70.0\% (median 45.6\,s) and serial \mosaic{} solves 21.7\% (median 120.0\,s). Independent \lmosaic{} is limited to $N \le 16$ by GPU memory. Boldface marks the best value in each column.}
\label{tab:main-results}
\centering
\scriptsize
\setlength{\tabcolsep}{2.5pt}
\begin{tabular}{lcc@{\hspace{8pt}}cc}
\hline
 & \multicolumn{2}{c}{$N = 16$} & \multicolumn{2}{c}{$N = 47$} \\
Planner & Solved (\%) & Med.\,(s) & Solved (\%) & Med.\,(s) \\
\hline
\fmosaic{} & \textbf{93.3} & \textbf{6.7} & \textbf{93.3} & \textbf{6.7} \\
\fmosaic{} w/o $M_{\mathrm{cheap}}$ & 68.3 & 45.2 & 78.3 & 27.2 \\
Speculative ablation & 88.3 & 11.5 & 90.0 & 7.1 \\
\hline
Independent \lmosaic{} & 83.3 & 11.6 & -- & -- \\
Skills as Options & 36.7 & 120.0 & 50.0 & 116.1 \\
Lazy Options & 36.7 & 120.0 & 38.3 & 120.0 \\
Parallel PRM & 10.0 & 120.0 & 10.0 & 120.0 \\
LM Agent & 85.0 & 47.8 & 85.0 & 43.1 \\
LM Agent + $M_{\mathrm{cheap}}$ & 78.3 & 43.6 & 85.0 & 46.0 \\
\hline
\end{tabular}
\end{table}

\textbf{Scaling, baselines, and span (Fig.~\ref{fig:results}, Table~\ref{tab:main-results}).} Table~\ref{tab:main-results} and Figs.~\ref{fig:results}--\ref{fig:agent} summarize the 60-layout benchmark (full numeric tables in Appendix~\ref{app:results}). Parallelism brings \fmosaic{} into the few-second regime. Relative to serial \lmosaic{} (70.0\%, median 45.6\,s), 8 workers reach 88.3\% in 10.9\,s median, and 16 workers already attain the full 93.3\% solve rate and $6.8\times$ median reduction to 6.7\,s ($4.1\times$ geometric-mean speedup over the 42 layouts solved by serial \lmosaic{}), solving 36.7\% of layouts within 5\,s and 66.7\% within 10\,s. Increasing to 47 workers keeps solve rate at 93.3\% and median at 6.7\,s (36.7\% within 5\,s, 63.3\% within 10\,s) while lowering mean time from 26.0\,s to 22.5\,s (Question~2). Returned plans are long-horizon (1--33 skills, mean 8.3, median 6 at $N = 47$), yet span stays low (mean 2.7, median 3, range 1--6), even for plans of 25--33 skills (Fig.~\ref{fig:results}(d), Question~1). Consistent with Obs.~\ref{obs:span} and Prop.~\ref{prop:logspan}, non-sequential search decouples evaluation depth from plan length.

Across worker counts, paired by whether $M_{\mathrm{cheap}}$ is used, non-sequential search gains more from added workers than sequential baselines on solve rate, mean time, and geometric-mean speedup (Fig.~\ref{fig:results}(b)--(c), Appendix~\ref{app:results}, Question~3). Without $M_{\mathrm{cheap}}$, scaling from $N = 1$ to $N = 47$ lifts \fmosaic{} w/o $M_{\mathrm{cheap}}$ from 21.7\% to 78.3\% solved ($2.19\times$ mean-time reduction, $10.29\times$ geometric-mean speedup on 13 commonly solved layouts), compared to 20.0\% to 50.0\% for \emph{Skills as Options} ($1.45\times$ mean time, $5.32\times$ geometric mean on 12 layouts, median 116.1\,s). With $M_{\mathrm{cheap}}$, \fmosaic{} rises from 70.0\% to 93.3\% ($2.72\times$ mean time, $4.06\times$ geometric mean on 42 layouts), whereas \emph{Lazy Options} rises from 18.3\% to 38.3\% ($1.25\times$ mean time, $2.26\times$ geometric mean on 10 layouts, median 120.0\,s). These sequential baselines primarily parallelize alternatives from reached states, adding breadth rather than shortening dependent chains. Overall, \fmosaic{} outperforms every baseline at both $N = 16$ and $N = 47$ (Question~4), while \fmosaic{} w/o $M_{\mathrm{cheap}}$ outperforms all three parallel search baselines and solves faster in the median than both language-model agents (27.2\,s vs.\ 43.1\,s and 46.0\,s). \emph{Parallel PRM}, which grows a roadmap of generator behaviors in synchronized rounds without an adaptive oracle or vertex extensions, solves only 10.0\% (6/60). \fmosaic{} also outperforms \emph{Independent \lmosaic{}} at every tested worker count ($N \in \{4, 8, 16\}$, e.g., 93.3\% and 6.7\,s vs.\ 83.3\% and 11.6\,s at $N = 16$; Table~\ref{tab:main-results}, Fig.~\ref{fig:results}(b)--(c)), favoring shared search over independent restarts while avoiding replicating $M_{\mathrm{cheap}}$ across GPU memory. Per-pattern breakdowns (Appendix~\ref{app:results}, Table~\ref{app:tab:by-pattern}) show \fmosaic{} solving all five individual interaction patterns at 100\% in 2.8--6.3\,s median (vs.\ 28.6--66.9\,s for \emph{LM Agent}).

The \emph{Speculative} ablation evaluates proposals directly from predicted endpoints and reuses results under approximate endpoint matching (Appendix~\ref{app:variants}). At $N = 16$, \emph{Speculative} solves fewer layouts and is slower than \fmosaic{} (88.3\% vs.\ 93.3\%, median 11.5\,s vs.\ 6.7\,s; Table~\ref{tab:main-results}). At $N = 47$, the gap narrows (90.0\%, median 7.1\,s, mean 24.0\,s vs.\ 22.5\,s), consistent with speculative execution helping when intermediate predictions hold and workers are abundant, while risking discarded evaluations when realized states diverge.

\textbf{Effect of scene clutter (Fig.~\ref{fig:objects}).} Adding objects increases state dimensionality and interaction branching, so parallel evaluation should help across clutter levels and matter most in dense scenes where serial planners time out. Grouping the 60 layouts as in Fig.~\ref{fig:objects} is consistent with this trend. On 3--5 objects (15 layouts) and 6 objects (15 layouts), \fmosaic{} reaches 100\% success by $N = 8$ and lowers median time at $N = 47$ to 4.8\,s and 5.9\,s (from 10.1\,s and 12.0\,s at $N = 4$). On 9 objects (14 layouts), success reaches 93\% with median 7.9\,s at $N = 47$. On the hardest 12-object layouts (16 layouts), scaling from serial \lmosaic{} to $N = 47$ lifts success from 50\% to 81\% and cuts median time from 110.3\,s to 19.4\,s, continuing to improve past $N = 16$ (29.4\,s) and $N = 32$ (23.7\,s). \fmosaic{} w/o $M_{\mathrm{cheap}}$ likewise rises on 12 objects from 25\% (median 120.0\,s) at $N = 4$ to 56\% (40.5\,s) at $N = 47$.

\begin{figure}[t]
\centering
\includegraphics[width=\columnwidth]{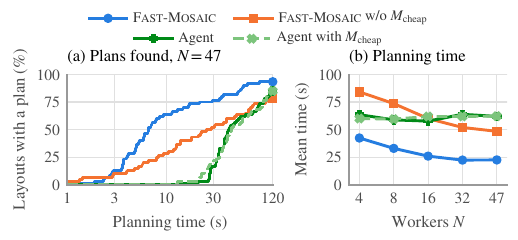}
\caption{Comparison between \fmosaic{} and tool-calling language-model agents across the 60 layouts. (a)~Share of layouts solved vs.\ planning time at $N = 47$. (b)~Mean planning time vs.\ workers $N$ (timeouts count as 120\,s; bands show one standard error).}
\label{fig:agent}
\end{figure}

\textbf{Language-model agents (Fig.~\ref{fig:agent}).} Beyond the shared simulator pool, both agents use remote compute (about \$0.20 per planning query), pretraining, and language descriptions of the task and skills that no other planner receives. Even so, at $N = 47$ \emph{LM Agent} and \emph{LM Agent + $M_{\mathrm{cheap}}$} solve fewer layouts than \fmosaic{} (85.0\% vs.\ 93.3\%), solve 0\% within 10\,s (vs.\ 63.3\%), and take over $6\times$ longer in the median (43.1\,s and 46.0\,s vs.\ 6.7\,s; Fig.~\ref{fig:agent}(a), Question~4). Increasing workers from $N = 4$ to $N = 47$ leaves mean planning time nearly flat (63.5\,s to 61.9\,s for \emph{LM Agent} and 60.0\,s to 62.2\,s for \emph{LM Agent + $M_{\mathrm{cheap}}$}; from $N = 1$ to $N = 47$, geometric-mean speedups are $1.02\times$ on 33 layouts and $0.99\times$ on 31 layouts; Fig.~\ref{fig:agent}(b), Question~3). Two measurements on \emph{LM Agent} help explain this: after the first batch, 79--98\% of skill calls across worker counts start from earlier-batch states (indicating frequent dependencies across batches), and at $N = 47$ \emph{LM Agent} spends 83\% of wall time waiting on remote model responses.

\input{sections/systems_analysis}

\subsection{Physical-Robot Evaluation}
\label{sec:robot}

\begin{table}[t]
\caption{Summary of the 14 physical-robot trials on the Kinova Gen3 arm (9 full-horizon replans across 7 replanned trials).}
\label{tab:robot-summary}
\centering
\scriptsize
\setlength{\tabcolsep}{3.5pt}
\begin{tabular}{lcc}
\hline
Metric & Range & Median \\
\hline
Goal reached / Planning calls ok & \multicolumn{2}{c}{14/14 \; / \; 23/23} \\
Initial plan length (skills) / span & 1--8 / 1--4 & 4.5 / 3.0 \\
Initial planning time (s) & 1.18--4.49 & 2.83 \\
Replan length (skills) / span (9 calls) & 3--5 / 2--4 & 3.0 / 2.0 \\
Replan planner time (s, 9 calls) & 1.03--4.32 & 1.63 \\
Replan wall time (s, 9 calls) & 2.41--6.88 & 3.24 \\
Planning share of plan + exec (\%) & 4.0--13.0 & 8.1 \\
\hline
\end{tabular}
\end{table}

We evaluate \fmosaic{} end to end on a physical 7-DoF Kinova Gen3 arm (Fig.~\ref{fig:scenes}(b)). Real-to-sim perception segments objects from RGB-D views with SAM~3~\cite{carion2025sam3} and estimates initial 6-DoF poses with FoundationPose~\cite{wen2024foundationpose}, after which dual-camera tracking streams live poses into the simulator (Appendix~\ref{app:robot-system}, Fig.~\ref{app:fig:perception}). \emph{Push} and \emph{Pull} run in closed loop under their flow-matching policies on tracked poses. For small pose offsets, empty-hand \emph{Move} and \emph{Pick} keep the planned skill sequence and recompute only that skill's motion or grasp from the measured arm state and tracked object poses (also recomputing the following \emph{Place} if \emph{Pick} changes grasp). Full-horizon replanning from the tracked state (10\,s budget) triggers if a skill or this local update fails, the arm exits joint tolerance, or an interaction leaves an object $>5$\,cm off plan and simulated verification of the remainder fails.

Table~\ref{tab:robot-summary} summarizes all 14 trials with 4--7 objects and 16 workers (per-trial metrics in Appendix~\ref{app:results}, Table~\ref{app:tab:robot-trials}). All 14 trials reached the goal and all 23 planning calls succeeded, with initial planning in 1.18--4.49\,s (median 2.83\,s). Seven trials triggered full-horizon replanning (1--3 replans each, 9 total), finding recovery plans of 3--5 skills in a median 1.63\,s of planner time (3.24\,s wall time including state synchronization). Planner time (excluding state synchronization) accounted for only 4.0--13.0\% (median 8.1\%) of combined planning and execution time, showing that \fmosaic{} sustains online execution and full-horizon replanning in these trials.

%% file: sections/systems_analysis.tex
\textbf{Shared batched world-model server.} Replicating $M_{\mathrm{cheap}}$ in every worker wastes GPU memory and can exhaust a 24\,GB GPU at high worker counts, making VRAM rather than CPU cores the scaling limit. Because a query to $M_{\mathrm{cheap}}$ takes only a few milliseconds, \fmosaic{} instead runs one shared server per GPU that combines waiting worker requests into fixed batches of 512 predictions (four 128-proposal worker batches) without waiting for the remaining workers. One 512-prediction pass takes 7.0\,ms against 15.1\,ms for four separate 128-prediction passes, allowing a single server to keep up with 47 workers without out-of-memory failures while keeping proposal and certification throughput within run-to-run variation of per-worker replication where both fit ($N \in \{16, 32\}$, detailed profiling in Appendix~\ref{app:model-sharing}).

\textbf{Scaling plateau.} Overall median planning time for \fmosaic{} with $M_{\mathrm{cheap}}$ plateaus beyond $N = 16$, reflecting both task complexity and planner-process overhead. Easier layouts (3--6 objects) are already solved in a few seconds by $N = 16$ with little remaining search to parallelize, whereas the hardest 12-object layouts (and \fmosaic{} w/o $M_{\mathrm{cheap}}$) continue improving through $N = 47$. At the same time, the share of time the planner process spends waiting for workers drops from 91\% at $N = 4$ to 24\% at $N = 47$, suggesting that serial graph updates, candidate-plan selection, oracle updates, and job assignment in this single process (Sec.~\ref{sec:parallel}) also limit further speedup (Appendix~\ref{app:implementation}).

%% file: sections/conclusion.tex
\section{Conclusion and Limitations}
\label{sec:conclusion}

\fmosaic{} parallelizes non-sequential skill-centric planning by decoupling graph management in a single planner process from asynchronous sampling, cheap world-model prediction on a shared batched GPU server, and simulator certification across a worker pool. Because a plan in a mosaic graph has span bounded by its extension depth rather than its length, \fmosaic{} evaluates independent parts of candidate plans in parallel while certifying every returned skill with $M_{\mathrm{expensive}}$ from a realized state. Across 60 cluttered layouts, 16 workers reduce median planning time from 45.6\,s for serial \lmosaic{} to 6.7\,s ($6.8\times$, and $4.1\times$ in geometric mean over the 42 commonly solved layouts) and raise the solve rate from 70.0\% to 93.3\%. At 47 workers, \fmosaic{} finds plans of up to 33 skills at a median span of 3, lifts 12-object solving from 50\% to 81\% (median 110.3\,s to 19.4\,s), and scales more steeply than sequential skill search and language-model agents, consistent with our hypothesis that the span of a planner's plans limits how much added workers lower its planning time. On a physical Kinova arm with 16 workers, all 14 trials reached the goal with a median initial planning time of 2.83\,s and a median planner time of 1.63\,s across nine full-horizon replanning calls (excluding state synchronization), demonstrating online planning and full-horizon replanning in these trials.

Several limitations define \fmosaic{}'s scope. First, overall median planning time with $M_{\mathrm{cheap}}$ plateaus beyond 16 workers: easier layouts are already solved in a few seconds, and the planner process's idle wait falls from 91\% ($N = 4$) to 24\% ($N = 47$), suggesting that its serial graph updates, candidate-plan selection, and job assignment also limit further speedup. Second, soundness holds with respect to $M_{\mathrm{expensive}}$ without a solution-cost bound, probabilistic completeness is analyzed only conditionally (Appendix~\ref{app:guarantees}), and asynchronous result arrival means runs with the same seed can return different plans. Finally, our evaluation covers a single-arm tabletop-and-shelf workspace with known object models and an offline-trained $M_{\mathrm{cheap}}$. Reducing serial overhead in the planner process, making \fmosaic{} anytime by continuing parallel search to improve solution cost after the first certified plan is found, interleaving execution of certified prefixes with search, and extending to multi-arm or mobile manipulation are natural next steps.

%% file: sections/appendix.tex
\appendices

\section{Span and Guarantees}
\label{app:theory}
\input{sections/appendix/theory}

\section{Implementation}
\label{app:impl}
\input{sections/appendix/implementation}

\section{Experimental Details and Additional Results}
\label{app:exp}
\input{sections/appendix/experiments}

%% file: sections/appendix/theory.tex
\providecommand{\gcert}{G_{\mathrm{cert}}}
\providecommand{\gopt}{G_{\mathrm{opt}}}
\newtheorem{apppro}[prop]{Proposition}

This appendix extends Prop.~\ref{prop:logspan} to partial connectors, states the certification-rounds result used in Sec.~\ref{sec:parallel}, and proves soundness.

\subsection{Span with Partial Connectors}
\label{app:expected}

Prop.~\ref{prop:logspan} excludes partial connectors. Call the earlier vertices whose states an evaluation uses the \emph{parents} of the vertex it returns. An extension has one parent (the vertex it extends), whereas a partial connector from $u$ aimed at $v$ has two parents ($u$ and $v$), so its extension depth is $d_g = 1 + \max(d_u, d_v)$.

Consider a mosaic graph of at most $m$ vertices, numbered in creation order so every parent is an earlier vertex. Suppose each vertex is, independently, a partial connector with probability $q$, an extension with probability $(1 - q)p$, and a generator with a sampled source state otherwise, with parents chosen independently of these types. A vertex then has, in expectation, $r = (1 - q)p + 2q$ parents through which depth can increase.

\begin{apppro}[Span with partial connectors]
\label{app:pro-partial}
In this model, if $0 < r < 1$, then
\begin{equation}
\label{app:eq-partial}
\mathbb{E}[d^{\ast}] \;\le\; \log_{1/r}(m) + \frac{1}{1 - r},
\end{equation}
and every plan $\Pi$ in the graph satisfies $s(\Pi) \le 2 + d^{\ast}$.
\end{apppro}

\begin{IEEEproof}
Condition on all parent choices, and let $T_k = \max_g \Pr[d_g \ge k]$ be the largest probability that any vertex has extension depth at least $k$ (with $T_0 = 1$). Fix any vertex $g$ and $k \ge 1$. If $g$ has a sampled source state, $d_g = 0 < k$. If $g$ extends an earlier vertex $g'$, then $d_g \ge k$ only if $d_{g'} \ge k - 1$. If $g$ is a partial connector with parents $u$ and $v$, then $d_g \ge k$ only if $d_u \ge k - 1$ or $d_v \ge k - 1$. Because the type of $g$ is independent of the depths of all earlier vertices, applying a union bound over the two parents in the partial-connector case gives
\[
\Pr[d_g \ge k] \;\le\; (1 - q)p\, T_{k-1} + 2q\, T_{k-1} \;=\; r\, T_{k-1}.
\]
Taking the maximum over $g$ gives $T_k \le r\, T_{k-1}$, and hence $T_k \le r^k$ by induction. A union bound over the at most $m$ vertices yields $\Pr[d^{\ast} \ge k] \le \min(1, m r^k)$. Summing over $k$ exactly as in the proof of Prop.~\ref{prop:logspan} (with $r$ in place of $p$) gives~\eqref{app:eq-partial}, and Obs.~\ref{obs:span}(ii) gives $s(\Pi) \le 2 + d^{\ast}$.
\end{IEEEproof}

For $q = 0$, we have $r = p$ and recover Prop.~\ref{prop:logspan}. The condition $r < 1$ requires $q < (1 - p)/(2 - p)$ (for example, $q < 1/3$ when $p = 1/2$).

\subsection{Rounds of Certification}
\label{app:lazy}

With $M_{\mathrm{cheap}}$, the expensive evaluations to schedule are certifications. A proposal \emph{depends} on another proposal if its source state or its target state is a state of that proposal (whether predicted or realized); a proposal predicted to be a partial connector does not wait for its target vertex (Appendix~\ref{app:proposal-scheduling}). At the time a candidate plan $\hat{\Pi}$ is selected, define the \emph{remaining depth} $\hat{\delta}(\rho)$ of a proposal $\rho$ as the number of certifications that must still run in sequence up to and including $\rho$: it is $0$ if $\rho$ is already certified, and otherwise one more than the largest remaining depth among the proposals it depends on (or $1$ if all its dependencies are already certified). Thus an uncertified proposal is eligible exactly when $\hat{\delta}(\rho) = 1$. The \emph{remaining span} $\hat{s}(\hat{\Pi})$ of $\hat{\Pi}$ is the largest remaining depth among the proposals of $\hat{\Pi}$. A \emph{round} is a set of certifications that run at the same time.

\begin{apppro}[Rounds of certification]
\label{app:pro-lazy}
Let a planner certify only eligible proposals, and let $\hat{\Pi}$ be a candidate plan. (i)~Certifying all proposals of $\hat{\Pi}$ (and the uncertified ancestors they depend on) takes at least $\hat{s}(\hat{\Pi})$ rounds. (ii)~If every certification succeeds and none changes or removes a proposal of $\hat{\Pi}$ or its ancestors, then $\hat{s}(\hat{\Pi})$ rounds suffice with enough workers.
\end{apppro}

\begin{IEEEproof}
(i)~A proposal of remaining depth $k \ge 2$ depends on a proposal of remaining depth $k - 1$ and is not eligible until that dependency is certified; by induction, it can be certified in round $k$ at the earliest. (ii)~Under the stated assumption, dependencies do not change across rounds, so certifying in round $k = 1, \dots, \hat{s}(\hat{\Pi})$ all needed proposals whose initial remaining depth was $k$ is a valid schedule.
\end{IEEEproof}

By the same counting as Obs.~\ref{obs:span}(ii), $\hat{s}(\hat{\Pi}) \le 2 + \hat{d}$, where $\hat{d}$ is the extension depth counted over uncertified vertices only (treating every already-certified vertex as having depth $0$, like a sampled-source generator).

\subsection{Asynchronous Merging and Guarantees}
\label{app:guarantees}
\label{app:properties}

Without $M_{\mathrm{cheap}}$, $\gcert$ is the mosaic graph, and \fmosaic{} needs no test before handing out a job or merging a result because three properties hold:
\begin{itemize}
\item \textbf{(P1) Required states exist when a job is handed out:} Every evaluation's source state (and target state for a connector) is $x_{\mathrm{start}}$, is sampled, or already belongs to a vertex in $\gcert$.
\item \textbf{(P2) The graph only grows:} Merging a result adds a vertex or an edge (or updates oracle and failure counts), and never modifies or removes an existing vertex, edge, or state.
\item \textbf{(P3) No order is prescribed:} Whether a behavior may enter $\gcert$ depends only on its own evaluation, not on other jobs in flight or completed.
\end{itemize}
With $M_{\mathrm{cheap}}$, (P3) still holds, whereas (P1) fails for proposals starting from predicted states that are not yet realized, and (P2) fails because certification replaces predicted states with realized ones and removes invalidated proposals while other jobs are in flight. \fmosaic{} restores (P1) by handing out only eligible proposals (whose required states are realized) and guards against changes from (P2) at merge time by accepting a result only if its proposal is still uncertified in $\gopt$ with the exact states it was evaluated with (Alg.~\ref{alg:fast-mosaic}, Line~\ref{fm:certify}).

\begin{apppro}[Soundness]
\label{app:pro-sound}
Every plan that \fmosaic{} returns is a path in $\gcert$, and every skill on it was evaluated by $M_{\mathrm{expensive}}$ from the realized state at which it starts in the plan, for any number of workers and any order in which results arrive.
\end{apppro}

\begin{IEEEproof}
\fmosaic{} returns only start-to-goal paths in $\gcert$ (Alg.~\ref{alg:fast-mosaic}, Line~\ref{fm:return}), so it suffices that every vertex and edge of $\gcert$ is a behavior returned by $M_{\mathrm{expensive}}$ for the states it is attached to. Without $M_{\mathrm{cheap}}$, this follows by induction on merged results: the states a result was evaluated with existed when its job was handed out by (P1), remain unchanged at merge time by (P2), and the result may be merged regardless of intervening work by (P3). With $M_{\mathrm{cheap}}$, a behavior enters $\gcert$ only through \textsc{Certify} after passing the merge check (Line~\ref{fm:certify}), ensuring that its proposal was eligible at hand-out (realized states) and still carries those same states at merge time. Neither case depends on the worker count or arrival order.
\end{IEEEproof}

\textbf{Probabilistic completeness.} We do not claim an unconditional completeness theorem. Assuming the serial planner is probabilistically complete under its oracle and samplers, completeness carries over to \fmosaic{} under four conditions. (1)~Every job chooses each skill with probability bounded away from zero regardless of other workers. (2)~Sampling on a worker retains the same support as in the serial planner. (3)~Every job finishes or times out after a bounded time, so no worker is permanently lost (Appendix~\ref{app:implementation}). (4)~With $M_{\mathrm{cheap}}$, every eligible proposal keeps a probability of being certified bounded away from zero, removed needed proposals can be regenerated, and certification does not starve the growth of $\gopt$. Without $M_{\mathrm{cheap}}$, the first three hold by construction when evaluation time limits are enforced; the fourth is not established here.

%% file: sections/appendix/implementation.tex
\subsection{Planner Process and Worker Jobs}
\label{app:implementation}

The single planner process owns $\gcert$, $\gopt$, proposal status, oracle statistics, and job assignment. Each of the $N$ workers is a separate process with its own SAPIEN environment, skill instances, and random state. Reusable grasp sets are computed once per object and shared across workers during parallel lazy planning so grasps are not recomputed.

Up to $N$ jobs run concurrently with no batch barrier: whenever a job finishes, the planner process merges its outcome, updates the oracle, and immediately hands out a new job to the idle worker from the current graph. Without $M_{\mathrm{cheap}}$, the oracle gives the worker a short ordered list of skills, and the worker samples and evaluates the first feasible skill call on its incrementally updated copy of the graph.

Before evaluating a connector, a worker reports the skill and the two vertices it links so subsequent draws avoid in-flight pairs (up to 8 redraws). Because this report is not an atomic reservation, two workers can occasionally evaluate the same pair concurrently, which costs an evaluation without affecting soundness. When a connector stops short of its target and its skill marks the behavior as usable (Appendix~\ref{app:skills}), the reached state enters $\gcert$ as a partial connector vertex. Without $M_{\mathrm{cheap}}$, a dead or timed-out worker is replaced and its call reported as failed; with $M_{\mathrm{cheap}}$, losing a worker terminates the planning call.

\subsection{Proposal Growth and Certification}
\label{app:proposal-scheduling}

With $M_{\mathrm{cheap}}$, each worker runs either a \textsc{Propose} job (sampling up to $K$ parameter sets for one skill on a graph snapshot and predicting their outcomes through the shared server) or an \textsc{Evaluate} job (running $M_{\mathrm{expensive}}$ on one proposal from its realized source and target states). Before inserting returned proposals into $\gopt$, the planner drops any proposal whose referenced source or target vertex is no longer live.

\textbf{Eligibility, re-prediction, and certification rules.} A generator proposal with a sampled source state is immediately eligible. Any other proposal becomes eligible once every proposal it depends on is certified, including the target generator of an ordinary connector; a proposal predicted to be a partial connector omits this target dependency because it need not reach that target to enter $\gcert$. When a certification succeeds with a realized end state differing from the prediction, dependents are checked against the state-matching tolerances (object poses, attachment, and hand pose by default, with an optional joint-coordinate check). Matching dependents are kept and rebound to the realized state, whereas nonmatching dependents are removed and their skills are queued for re-prediction on idle workers before further proposal growth. Failed certifications remove the proposal and its dependents. Alongside candidate-plan certification, \fmosaic{} retains \lmosaic{}'s~\cite{lazymosaic} random-certification and stall rules over eligible proposals starting from start-reachable certified vertices (Table~\ref{app:parameters}): with small probability it certifies a random eligible proposal, and after 20 updates (added batches or certifications) without certified-graph progress it certifies eligible proposals in order of cost-to-source plus proposal cost.

\textbf{Candidate-plan selection and duplicate handling.} \textsc{DisjointPaths} (Alg.~\ref{alg:fast-mosaic}) computes shortest-path costs from the start and to the goal in $G = \gcert \cup \gopt$, visits vertices on goal paths in increasing total-cost order, and greedily accepts up to $N$ plans whose uncertified proposals and ancestors are pairwise disjoint (skipping vertices already visited on earlier candidates). The selection is cached and reused until $\gopt$ changes or a new certified vertex reaches the goal. Each \textsc{Evaluate} job carries an evaluation key (skill class, serialized parameters, and rounded source and target states) to suppress duplicate in-flight submissions and reuse cached simulator outcomes. Finished certification results for proposals that remain predicted but temporarily ineligible are buffered; a result enters \textsc{Certify} only when its proposal is uncertified and eligible with the same evaluation key, and is discarded otherwise.

\subsection{Sharing the Cheap World Model}
\label{app:model-sharing}

One server process loads $M_{\mathrm{cheap}}$ on the GPU, and all workers proxy inference requests to it. The server concatenates waiting worker requests into fixed inference batches of $4K = 512$ predictions (padding shorter batches and splitting larger ones) and returns outputs without waiting for remaining workers. Generator and connector sampling remain on workers against boundary tables in shared memory, while the planner process stays CPU-only.

\textbf{Server profiling.} Replicating $M_{\mathrm{cheap}}$ per worker on a 24\,GB GPU ran out of memory in one of four runs at $N = 47$, with the other three peaking at 23.8\,GB. With one shared server, 90 runs at $N = 47$ had zero out-of-memory errors and peaked at 18.1\,GB. When the server started an inference pass at $N = 47$, it found on average 2.6 waiting worker requests (95th percentile 9, maximum 35). One 512-prediction pass took 7.0\,ms versus 15.1\,ms for four 128-prediction passes, with identical predictions across approximately 100{,}000 queries; increasing the batch size to 1024 left mean per-worker latency unchanged at $N = 47$ and raised it by $1.2\times$ at $N \in \{16, 32\}$. Where per-worker replication fit ($N \in \{16, 32\}$), throughput stayed within run-to-run variation: the shared server produced $1.17\times$ and $1.14\times$ as many proposals/s ($0.95\times$ and $0.98\times$ as many certifications/s), and was faster on four of eight paired runs for each metric and worker count.

\begin{figure*}[t]
\centering
\begin{tikzpicture}[inner sep=0pt, outer sep=0pt]
  \node[anchor=south west] (img) at (0,0) {\includegraphics[width=0.96\textwidth]{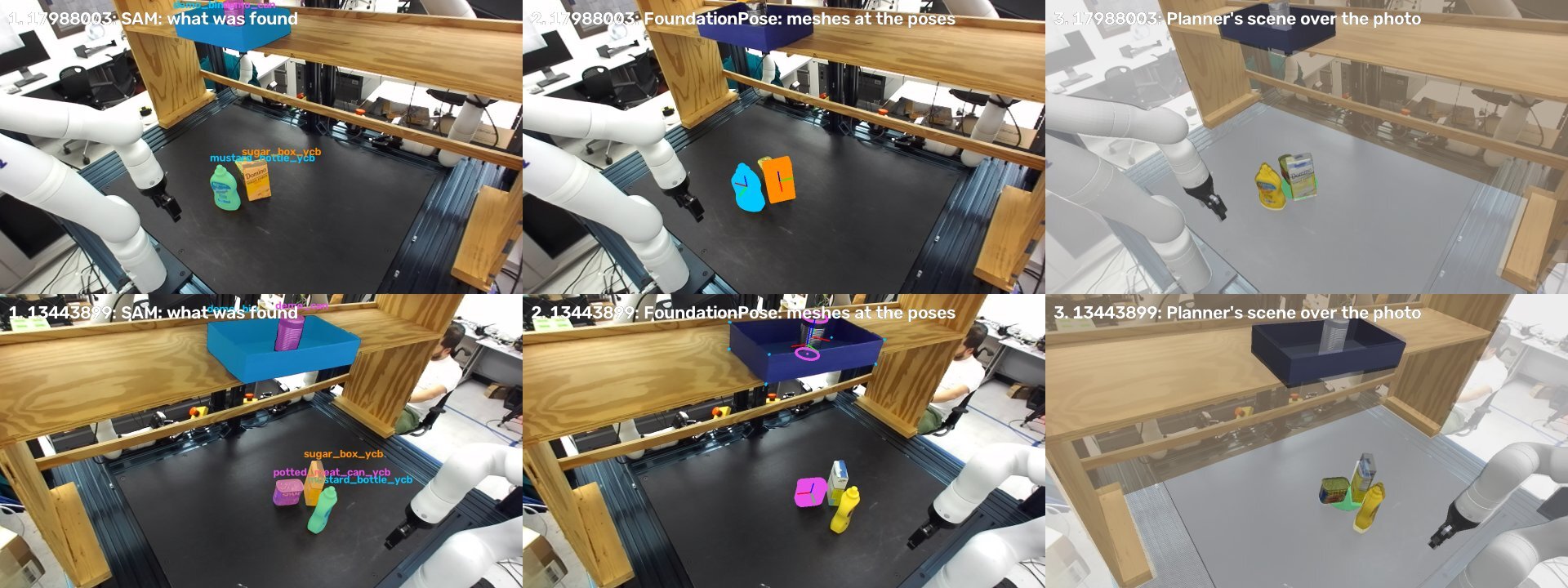}};
  \begin{scope}[x={(img.south east)}, y={(img.north west)}]
    \node[anchor=south, font=\footnotesize\bfseries] at (0.1667, 1.015) {(a)~SAM~3 segmentation};
    \node[anchor=south, font=\footnotesize\bfseries] at (0.5000, 1.015) {(b)~FoundationPose 6-DoF poses};
    \node[anchor=south, font=\footnotesize\bfseries] at (0.8333, 1.015) {(c)~Reconstructed simulator scene};
    \node[anchor=south, rotate=90, font=\footnotesize\bfseries] at (-0.008, 0.75) {Camera~1};
    \node[anchor=south, rotate=90, font=\footnotesize\bfseries] at (-0.008, 0.25) {Camera~2};
  \end{scope}
\end{tikzpicture}
\caption{Real-to-sim perception pipeline across the two calibrated RGB-D cameras (rows). From left to right: (a)~SAM~3~\cite{carion2025sam3} object segmentation, (b)~FoundationPose~\cite{wen2024foundationpose} 6-DoF mesh registration, and (c)~the reconstructed SAPIEN planning scene overlaid on each camera view. Combining both viewpoints resolves occlusions on the tabletop and upper shelf before fusing live poses into the simulator.}
\label{app:fig:perception}
\end{figure*}

\subsection{Oracle and Sampling Rules}
\label{app:oracle}

The oracle and samplers follow \mosaic{} and \lmosaic{}~\cite{mosaic,lazymosaic}. For each skill $i$, the oracle tracks evaluation and success counts $(q_i, s_i)$, updated only from $M_{\mathrm{expensive}}$ and never from predictions. Let $\eta$ be the edge-to-vertex ratio $|E| / \max(1, |V|)$ clipped to $[p_{\mathrm{lb}}, p_{\mathrm{ub}}]$. With probability $1 - \eta$ the oracle restricts selection to connectors (when connectors exist), and otherwise considers all skills. Within the chosen set, it selects the skill maximizing
\begin{equation}
\label{app:oracle-score}
 a_i = \alpha \bar{s}_i + (1 - \alpha)\sqrt{\frac{\log\!\left(\max\!\left(1, \sum_j (q_j + 1)\right)\right)}{q_i + 1}} + z_i,
\end{equation}
where $\bar{s}_i = s_i / q_i$ (zero if $q_i = 0$) and $z_i \sim \mathcal{N}(0, 1)$ is drawn freshly at each step.

\textbf{Generators and connectors.} A generator starts either from a graph vertex (drawn uniformly among vertices satisfying its precondition) or from a sampled source state built from the start or a goal-consistent reference. Without $M_{\mathrm{cheap}}$ each case has probability $0.5$, and with $M_{\mathrm{cheap}}$ graph sources receive an initial allocation of $0.75K$ slots per batch before sampling rejection; these fractions play the role of the extension probability $p$ in Prop.~\ref{prop:logspan}. Connector draws choose uniformly among feasible modes (start-to-unreached, unreached-to-goal, reached-to-goal, general pair, join to a goal-reaching vertex, and continuation from a partial connector), favoring near pairs and penalizing prior failed pairs.

\textbf{Proposal cost.} Each predicted evaluation is retained independently with its predicted success probability $\hat{p}$ and assigned optimistic search cost
\begin{equation}
\label{app:proposal-cost}
 \widehat{c} = 2\max(c, 0) - \log\max(\hat{p}, 10^{-6}) + 50\max(u, 0),
\end{equation}
where $c$ is predicted motion cost and $u$ is ensemble translational spread (zero for our single-network $M_{\mathrm{cheap}}$). Certified path cost uses joint-space trajectory length.

\subsection{Parallel Baselines}
\label{app:baselines}

All baselines use the same skill library and 120\,s budget as \fmosaic{}, and all except \emph{Independent \lmosaic{}} share the same $N$-worker SAPIEN pool.

\textbf{Skills as Options.} This baseline runs asynchronous forward search from evaluated states, expanding queued states by sampling generators when the hand is empty and placements when holding an object (placing a held target in the goal region with probability $0.5$). Up to $N$ evaluations run concurrently. When a generator selects an arm configuration different from the parent state, an adapter evaluates the generator first and then any required \emph{Move} from the parent state, accepting the successor only if both succeed and ordering \emph{Move} before the generator in the returned plan.

\textbf{Lazy Options.} This is the lazy forward-search counterpart. The planner process expands a forward tree using $M_{\mathrm{cheap}}$ (predicting each generator together with any required \emph{Move}), while workers certify eligible steps along cheapest predicted goal paths from certified parent states. Failed steps prune their subtrees and mismatched realized states drop incompatible children.

\textbf{Parallel PRM.} This baseline grows a roadmap in synchronized rounds. Each round evaluates generators from the start and from sampled states, adds sampled goals, and then runs a connector phase linking each new vertex to its nearest neighbors by object-position distance (Table~\ref{app:parameters}). Evaluations within a phase run in parallel on workers, but outcomes are merged in input order at phase boundaries before searching the roadmap.

\textbf{Independent \lmosaic{}.} This baseline runs $N \in \{4, 8, 16\}$ independent serial \lmosaic{} processes in parallel, each with its own graph, its own copy of $M_{\mathrm{cheap}}$, and a distinct seed ($10s + 1 + 1000k$ for layout seed $s$ and copy $k$). Once any copy finds a plan, remaining copies stop and the earliest planning time is reported. GPU memory limits this baseline to $N \le 16$.

\textbf{LM Agent and LM Agent + $M_{\mathrm{cheap}}$.} Both agents use \texttt{claude-opus-5-5} with adaptive thinking, medium effort, prompt caching, and a system prompt describing the task, skills, coordinates, and remaining wall-clock budget (which includes API latency, thinking, tool handling, and simulation). The base agent interacts via four tools: \texttt{get\_scene}, \texttt{list\_skills}, \texttt{simulate\_batch} (up to $N$ concurrent evaluations from reached states), and \texttt{submit} (succeeding only for a reached state passing the goal test). \emph{LM Agent + $M_{\mathrm{cheap}}$} adds \texttt{predict\_batch} (up to 512 predictions in the planner process, allowing chains over predicted states) and \texttt{certify\_batch} (assigning up to $N$ predicted chains to workers, each evaluated sequentially from its nearest simulated ancestor). Both \emph{Lazy Options} and \emph{LM Agent + $M_{\mathrm{cheap}}$} run $M_{\mathrm{cheap}}$ inside their planner process rather than through \fmosaic{}'s shared server.

\subsection{Speculative Ablation}
\label{app:variants}

The MPLP-style \emph{Speculative} ablation removes the eligibility filter when handing out candidate-plan proposals, allowing workers to evaluate from predicted source and target states stored with each job. Once a proposal later becomes eligible, its finished result is reused if those predicted states match the realized ones under the state-matching tolerances; otherwise the result is discarded and the proposal is re-evaluated from the realized states. All other rules match \fmosaic{}.

\subsection{Parameter Settings}
\label{app:settings}

Table~\ref{app:parameters} lists the planner, baseline, and hardware settings used in Sec.~\ref{sec:experiments}.

\begin{table}[t]
\centering
\scriptsize
\renewcommand{\arraystretch}{0.95}
\setlength{\tabcolsep}{3pt}
\caption{Planner, baseline, and hardware parameters used in Sec.~\ref{sec:experiments}.}
\label{app:parameters}
\begin{tabular}{@{}ll@{}}
\hline
Parameter & Value \\
\hline
\multicolumn{2}{@{}l}{\emph{\fmosaic{}}} \\
Planning budget & 120\,s \\
Workers $N$ & 1, 4, 8, 16, 32, 47 \\
Proposal batch $K$ / server batch & 128 / 512 \\
Candidate plans selected & up to $N$ \\
Random-certification probability & 0.01 \\
Stall threshold & 20 updates without progress \\
Connector penalty / redraw limit & 100 / 8 \\
Oracle $\alpha$ / $[p_{\mathrm{lb}}, p_{\mathrm{ub}}]$ & 0.3 / $[0.2, 0.8]$ \\
Dependent matching (pos., ori.) & 2.5\,cm, $5^\circ$ (joint opt.\ 0.05\,rad) \\
CUDA MPS cap (workers / server) & 25\% / uncapped \\
\hline
\multicolumn{2}{@{}l}{\emph{Baselines}} \\
Options: max depth / samples per skill & 100 / 4 \\
Parallel PRM: gen.\ / goals / neighbors & 20 / 3 / 2 per round \\
LM agents: predictions per request & 512 \\
\hline
\multicolumn{2}{@{}l}{\emph{Physical robot}} \\
Workers / replanning budget & 16 / 10\,s \\
Local \emph{Move} update threshold & $1^\circ$ (arm) or 1\,cm (object) \\
Post-interaction verification threshold & 5\,cm planar drift \\
\hline
\end{tabular}
\end{table}

\subsection{Physical-Robot System Architecture}
\label{app:robot-system}

\textbf{Perception and pose tracking.} Two calibrated RGB-D cameras observe the workspace (Fig.~\ref{app:fig:perception}); SAM~3~\cite{carion2025sam3} segments objects and FoundationPose~\cite{wen2024foundationpose} registers their meshes, checking poses against allowed resting supports. Each camera tracks objects independently while a fusion process combines observations in capture-time order, estimates static camera offsets, filters planar position and yaw, rejects support-inconsistent outliers, and preserves capture timestamps so controllers detect stale poses.

\textbf{Skill execution and local motion updates.} \emph{Push} and \emph{Pull} run their flow-matching policies in closed loop on tracked poses and measured joints via inverse kinematics. Empty-hand \emph{Move} and \emph{Pick} retain the planned skill sequence while recomputing only the next skill's motion in a separate simulator instance: an empty-hand \emph{Move} is recomputed when the arm or an object deviates beyond the threshold in Table~\ref{app:parameters}, and \emph{Pick} transforms the planned grasp with the object's observed planar motion (respecting symmetries) and recomputes its approach and lift. If that grasp is unavailable, \emph{Pick} samples another and recomputes the following \emph{Place} to its planned destination. A carried \emph{Move} retains its planned trajectory.

\textbf{Full-horizon replanning.} A persistent planner service keeps its 16 workers, skills, and shared $M_{\mathrm{cheap}}$ server running between calls, replacing only the initial state with a snapshot of measured joints and tracked object poses (10\,s budget). Replanning triggers under the conditions in Sec.~\ref{sec:robot}; after a \emph{Push} or \emph{Pull}, the 5\,cm planar drift check covers all tracked objects, including indirectly moved clutter.

%% file: sections/appendix/experiments.tex
\subsection{Benchmark Layouts}
\label{app:layouts}

The simulated benchmark comprises 60 Kinova tabletop and shelf layouts with 3--12 movable household objects: 43 layouts constructed around nine multi-step interaction patterns and 17 random layouts filtered to require more than a single pick-and-place. Table~\ref{app:tab:patterns} summarizes the benchmark composition.

\begin{table*}[t]
\caption{Composition of the 60 simulated benchmark layouts across the nine structured interaction patterns (43 layouts) and the 17 random layouts.}
\label{app:tab:patterns}
\centering
\footnotesize
\setlength{\tabcolsep}{5pt}
\begin{tabular}{llcc}
\hline
Pattern & Required enabling interaction & Layouts & Objects \\
\hline
Clear the goal (\texttt{a}) & Move blocking object(s) out of the goal region & 6 & 3--12 \\
Clear the start (\texttt{b}) & Remove object(s) 1--4\,cm in front of the target blocking every grasp & 6 & 3--12 \\
Clear in between (\texttt{c}) & Clear clutter blocking the transport path to the goal & 6 & 4--12 \\
Regrasp (\texttt{d}) & Place and re-pick a pinched target to change grasp pose & 4 & 3--12 \\
Move before grasp (\texttt{e}) & Push or pull a pinched or backed target into a graspable pose & 6 & 4--12 \\
Clear start + goal (\texttt{a+b}) & Free both the target and the goal region & 6 & 3--12 \\
Clear goal + regrasp (\texttt{a+d}) & Clear the goal and regrasp the target & 3 & 4--9 \\
Clear goal + move before grasp (\texttt{a+e}) & Clear the goal and reposition the target before grasping & 3 & 5--12 \\
Clear start + in between (\texttt{b+c}) & Clear clutter around the target and along the transport path & 3 & 5--12 \\
Random, clear the goal & Random layouts requiring goal clearing & 5 & 3--9 \\
Random, reposition the target & Random layouts requiring target repositioning & 12 & 3--12 \\
\hline
\end{tabular}
\end{table*}

\subsection{Skill Library}
\label{app:skills}

The library comprises eight skills (four generators and four connectors): the generators \emph{TopPick} and \emph{SidePick}, the connectors \emph{Move} and \emph{Place}, and a generator and a connector for each of \emph{Push} and \emph{Pull} (Table~\ref{app:tab:skills}).

\begin{table*}[t]
\caption{Summary of the eight skills in the library (G: generator, C: connector; TCP: tool center point).}
\label{app:tab:skills}
\centering
\scriptsize
\setlength{\tabcolsep}{4pt}
\begin{tabular}{llp{5.5cm}p{6.6cm}}
\hline
Skill & Role & Preconditions and parameters & Behavior and returned attachment \\
\hline
TopPick & G & Empty hand; at least one movable object. Samples object, antipodal grasp, and feasible pregrasp arm pose with TCP $+z$ strictly within $45^\circ$ of world $+z$. & Open hand, screw approach, close, and 3\,cm vertical lift. Returns holding the selected object. \\
SidePick & G & Same preconditions as TopPick; complementary TCP orientation family ($\ge 45^\circ$ from world $+z$). & Same Pick procedure. Returns holding the selected object. \\
Move & C & Matching movable-object poses and same held object; no sampled parameters. & SRMP joint-space motion (with carried geometry when holding). Preserves attachment. \\
Place & C & Physically held object is the sole source--target object mismatch; target vertex or goal supplied by planner. & Carry to preplace, screw descent, open, settle, retreat, and (for graph targets) move to destination arm pose. Releases object. \\
Push & G, C & Empty hand; enabled object (all except small can) within $10^\circ$ of upright. G samples object, face, direction ($\pm 15^\circ$ of face normal), distance (5--30\,cm), and turn ($\pm 45^\circ$); C commands toward mismatched object target. & Closed-loop flow-matching stroke with half-closed hand; connectors add an SRMP joint move to the target arm pose when all objects match the target. No attachment. \\
Pull & G, C & Empty hand; enabled open container (bin, bowl, or mug) resting within 1\,cm of support surface. G samples container, direction ($\pm 90^\circ$ toward base), distance (5--15\,cm), and turn ($\pm 45^\circ$); C commands toward mismatched target. & Closed-loop flow-matching drag with open hand; connectors add an SRMP joint move to the target arm pose when all objects match the target. No attachment. \\
\hline
\end{tabular}
\end{table*}

\textbf{Geometric skills and motion planning.} \emph{TopPick} and \emph{SidePick} sample antipodal grasp candidates online from each object's collision geometry (up to 96 per object, cached in memory during the planning query and shared across workers in parallel lazy planning), select a collision-free pregrasp via batched IK, approach, close, and lift by 3\,cm. \emph{Move} and \emph{Place} are parameter-free connectors; \emph{Place} tries yaw-symmetric orientations at the destination, descends to release, retreats, and marks a partial connector if surrounding clutter shifts after a valid placement. Free-space arm motions use SRMP~\cite{mishani2025srmp} (weighted A*, $1^\circ$ joint resolution, 1\,s per-query budget) with VAMP~\cite{thomason2024vamp} collision models and a mesh-collision fallback. Across all skills, target reaching uses tolerances of 2.5\,cm and $5^\circ$ on object poses (up to yaw symmetry) and 0.25\,rad per arm joint; dependent-proposal matching after certification uses the separate tests in Appendix~\ref{app:proposal-scheduling}.

\textbf{Flow-matching Push and Pull.} Each of \emph{Push} and \emph{Pull} is rolled out in closed loop by a dedicated conditional flow-matching policy~\cite{lipman2023flow} (velocity MLP and done classifier totaling 1.13\,M parameters) running on a single CPU thread at 5\,Hz over goal-frame pose, velocity, and contact observations; each pass predicts 8 hand waypoints, tracking the first two at 60\,Hz via collision-free IK before replanning. Training data is collected in simulation using a closed-loop multi-contact steering expert (up to 6 contacts per rollout, using collision-free contact repositioning) on randomized object poses and commands under randomized friction, mass/inertia, and mid-stroke pose perturbations, followed by two rounds of expert-takeover rollouts trained on expert segments with commanded and hindsight goals (175{,}275 train / 19{,}475 val rollouts for \emph{Push}; 40{,}500 / 4{,}500 for \emph{Pull}). Both skills retain strokes that satisfy their progress test (excluding \emph{Pull} outcomes that drag a container off its support); for connectors, an SRMP joint move completes a full edge if all objects match the target, and otherwise the reached state enters the graph as a partial connector.

\subsection{World Models}
\label{app:world-models}

\textbf{High-fidelity world model ($M_{\mathrm{expensive}}$).} Physics evaluations run in ManiSkill3~\cite{tao2024maniskill3} backed by SAPIEN~\cite{Xiang_2020_SAPIEN}; before each evaluation, the simulator resets to the skill's source state with zeroed joint velocities.

\textbf{Cheap learned world model ($M_{\mathrm{cheap}}$).} Following \lmosaic{}~\cite{lazymosaic}, $M_{\mathrm{cheap}}$ is a permutation-equivariant Transformer over one call token and one token per movable object. A 4-layer first encoder predicts per-object pose deltas, and a 2-layer second encoder predicts skill success probabilities, multimodal end-hand poses, and arm-joint guesses refined via differentiable damped-least-squares IK. Training data is collected offline by running \mosaic{} (with the SRMP-backed geometric skills and trained \emph{Push}/\emph{Pull} policies in SAPIEN) across random Kinova layouts strictly excluding all held-out evaluation seeds, recording every evaluated generator and connector call together with its input states, parameters, and realized outcomes. Because \mosaic{} invokes SRMP inside \emph{Move}, \emph{Place}, \emph{Pick}, and connector completions, the dataset directly captures SRMP's motion-planning feasibility and IK solutions on the planner's state distribution; a simulation post-pass additionally reconstructs generator source states and augments IK supervision by replaying connector target poses through the motion planner. We train a single network from scratch on this dataset and recalibrate its success probabilities on skill-balanced outcomes. In parallel \fmosaic{}, one shared GPU server batches waiting worker requests into fixed 512-prediction passes (Appendix~\ref{app:model-sharing}).

\subsection{Additional Results}
\label{app:results}

Tables~\ref{app:tab:by-pattern} and~\ref{app:tab:scaling} report the per-pattern results at $N = 47$ and the full scaling numbers across $N \in \{1, 4, 8, 16, 32, 47\}$ for all 60 simulated layouts. Table~\ref{app:tab:robot-trials} gives the per-trial metrics for all 14 physical-robot trials summarized in Table~\ref{tab:robot-summary}.

\begin{table*}[t]
\caption{Per-pattern planning results at $N = 47$ (\emph{Independent \lmosaic{}} at $N = 16$) across the 60 simulated layouts (share of layouts solved in \% / median planning time in seconds; timeouts count as 120\,s). Column headers correspond to the pattern codes in Table~\ref{app:tab:patterns} with layout counts in parentheses; \emph{Random} combines the 17 random layouts.}
\label{app:tab:by-pattern}
\centering
\scriptsize
\setlength{\tabcolsep}{1.8pt}
\begin{tabular}{@{}lcccccccccc@{}}
\hline
Planner & \texttt{a} & \texttt{b} & \texttt{c} & \texttt{d} & \texttt{e} & \texttt{a+b} & \texttt{a+d} & \texttt{a+e} & \texttt{b+c} & Random \\
 & (6) & (6) & (6) & (4) & (6) & (6) & (3) & (3) & (3) & (17) \\
\hline
\fmosaic{} & 100 / 5.1 & 100 / 2.8 & 100 / 6.3 & 100 / 5.4 & 100 / 6.0 & 83 / 15.0 & 100 / 7.2 & 100 / 14.8 & 67 / 60.7 & 88 / 17.3 \\
\fmosaic{} w/o $M_{\mathrm{cheap}}$ & 100 / 16.1 & 100 / 20.5 & 83 / 49.5 & 100 / 7.2 & 100 / 20.8 & 50 / 110.8 & 100 / 12.8 & 33 / 120.0 & 33 / 120.0 & 71 / 12.6 \\
Speculative ablation & 100 / 4.7 & 100 / 3.1 & 100 / 5.7 & 100 / 6.6 & 100 / 6.9 & 100 / 10.6 & 100 / 5.6 & 100 / 21.7 & 33 / 120.0 & 76 / 21.4 \\
\hline
Skills as Options & 17 / 120.0 & 33 / 120.0 & 50 / 65.5 & 100 / 19.4 & 100 / 18.0 & 0 / 120.0 & 100 / 18.8 & 0 / 120.0 & 33 / 120.0 & 59 / 48.8 \\
Lazy Options & 17 / 120.0 & 17 / 120.0 & 33 / 120.0 & 100 / 22.5 & 100 / 23.6 & 0 / 120.0 & 67 / 54.1 & 0 / 120.0 & 67 / 67.1 & 29 / 120.0 \\
Parallel PRM & 0 / 120.0 & 0 / 120.0 & 0 / 120.0 & 50 / 97.0 & 50 / 107.2 & 0 / 120.0 & 0 / 120.0 & 0 / 120.0 & 0 / 120.0 & 6 / 120.0 \\
Independent \lmosaic{} ($N=16$) & 100 / 7.4 & 100 / 4.6 & 100 / 10.3 & 100 / 10.9 & 100 / 10.5 & 67 / 38.3 & 100 / 30.0 & 67 / 35.9 & 33 / 120.0 & 71 / 12.0 \\
LM Agent & 100 / 38.3 & 100 / 28.6 & 100 / 44.3 & 100 / 33.2 & 100 / 66.9 & 83 / 42.8 & 100 / 51.5 & 100 / 76.7 & 33 / 120.0 & 65 / 63.9 \\
LM Agent + $M_{\mathrm{cheap}}$ & 100 / 28.0 & 100 / 44.7 & 83 / 55.6 & 100 / 35.6 & 67 / 94.4 & 100 / 38.1 & 100 / 46.1 & 100 / 97.3 & 67 / 109.3 & 71 / 45.8 \\
\hline
\end{tabular}
\end{table*}

\begin{table*}[t]
\caption{Numeric scaling with worker count $N$ across all 60 layouts (120\,s budget, timeouts count as 120\,s). For each planner we report layouts solved (\%), median and mean planning time (s), and the geometric-mean speedup (paired $N = 1$ to $N$ planning-time ratio over layouts solved at both counts, with count $n$ in parentheses). The $N = 1$ reference is serial \lmosaic{} for \fmosaic{} and \emph{Independent \lmosaic{}}, serial \mosaic{} for \fmosaic{} w/o $M_{\mathrm{cheap}}$, and each remaining planner's own $N = 1$ run; \emph{Parallel PRM} speedups are omitted since $n = 1$.}
\label{app:tab:scaling}
\centering
\scriptsize
\setlength{\tabcolsep}{3.5pt}
\begin{tabular}{llcccccc}
\hline
Planner & Metric & $N=1$ & $N=4$ & $N=8$ & $N=16$ & $N=32$ & $N=47$ \\
\hline
\fmosaic{} & Solved (\%) & 70.0 & 80.0 & 88.3 & 93.3 & 91.7 & 93.3 \\
 & Median / Mean (s) & 45.6 / 61.3 & 17.0 / 42.4 & 10.9 / 33.0 & 6.7 / 26.0 & 6.4 / 22.4 & 6.7 / 22.5 \\
 & Geom.\ speedup ($n$) & 1.00$\times$ (42) & 2.28$\times$ (40) & 2.61$\times$ (42) & 4.12$\times$ (42) & 4.07$\times$ (42) & 4.06$\times$ (42) \\
\hline
\fmosaic{} w/o $M_{\mathrm{cheap}}$ & Solved (\%) & 21.7 & 43.3 & 56.7 & 68.3 & 73.3 & 78.3 \\
 & Median / Mean (s) & 120.0 / 106.1 & 120.0 / 84.2 & 87.5 / 73.5 & 45.2 / 60.0 & 27.0 / 52.0 & 27.2 / 48.4 \\
 & Geom.\ speedup ($n$) & 1.00$\times$ (13) & 3.85$\times$ (10) & 3.92$\times$ (13) & 5.02$\times$ (13) & 6.59$\times$ (13) & 10.29$\times$ (13) \\
\hline
Speculative ablation & Solved (\%) & 55.0 & 83.3 & 80.0 & 88.3 & 91.7 & 90.0 \\
 & Median / Mean (s) & 93.9 / 77.0 & 20.5 / 42.1 & 14.7 / 42.1 & 11.5 / 31.4 & 8.4 / 23.8 & 7.1 / 24.0 \\
 & Geom.\ speedup ($n$) & 1.00$\times$ (33) & 2.57$\times$ (33) & 3.06$\times$ (33) & 4.89$\times$ (33) & 6.15$\times$ (33) & 5.93$\times$ (33) \\
\hline
Skills as Options & Solved (\%) & 20.0 & 33.3 & 35.0 & 36.7 & 45.0 & 50.0 \\
 & Median / Mean (s) & 120.0 / 108.7 & 120.0 / 92.9 & 120.0 / 88.5 & 120.0 / 83.8 & 120.0 / 78.2 & 116.1 / 74.9 \\
 & Geom.\ speedup ($n$) & 1.00$\times$ (12) & 2.80$\times$ (11) & 3.46$\times$ (12) & 5.70$\times$ (12) & 6.77$\times$ (12) & 5.32$\times$ (12) \\
\hline
Lazy Options & Solved (\%) & 18.3 & 30.0 & 25.0 & 36.7 & 35.0 & 38.3 \\
 & Median / Mean (s) & 120.0 / 109.0 & 120.0 / 97.1 & 120.0 / 100.7 & 120.0 / 90.6 & 120.0 / 87.6 & 120.0 / 87.3 \\
 & Geom.\ speedup ($n$) & 1.00$\times$ (11) & 2.02$\times$ (10) & 1.47$\times$ (7) & 2.52$\times$ (10) & 3.06$\times$ (11) & 2.26$\times$ (10) \\
\hline
Parallel PRM & Solved (\%) & 1.7 & 5.0 & 6.7 & 10.0 & 10.0 & 10.0 \\
 & Median / Mean (s) & 120.0 / 118.4 & 120.0 / 117.7 & 120.0 / 116.6 & 120.0 / 115.1 & 120.0 / 114.7 & 120.0 / 114.7 \\
 & Geom.\ speedup ($n$) & -- & -- & -- & -- & -- & -- \\
\hline
Independent \lmosaic{} & Solved (\%) & 70.0 & 76.7 & 80.0 & 83.3 & -- & -- \\
 & Median / Mean (s) & 45.6 / 61.3 & 21.2 / 45.1 & 18.7 / 43.0 & 11.6 / 33.8 & -- & -- \\
 & Geom.\ speedup ($n$) & 1.00$\times$ (42) & 1.88$\times$ (42) & 2.25$\times$ (42) & 2.78$\times$ (42) & -- & -- \\
\hline
LM Agent & Solved (\%) & 55.0 & 75.0 & 76.7 & 85.0 & 78.3 & 85.0 \\
 & Median / Mean (s) & 101.6 / 81.7 & 47.9 / 63.5 & 40.3 / 58.8 & 47.8 / 57.7 & 52.3 / 63.9 & 43.1 / 61.9 \\
 & Geom.\ speedup ($n$) & 1.00$\times$ (33) & 1.18$\times$ (30) & 1.27$\times$ (26) & 1.14$\times$ (32) & 1.05$\times$ (30) & 1.02$\times$ (33) \\
\hline
LM Agent + $M_{\mathrm{cheap}}$ & Solved (\%) & 51.7 & 76.7 & 76.7 & 78.3 & 80.0 & 85.0 \\
 & Median / Mean (s) & 100.3 / 81.6 & 40.9 / 60.0 & 39.8 / 59.5 & 43.6 / 61.8 & 48.6 / 62.0 & 46.0 / 62.2 \\
 & Geom.\ speedup ($n$) & 1.00$\times$ (31) & 1.24$\times$ (29) & 1.24$\times$ (29) & 1.10$\times$ (29) & 1.06$\times$ (29) & 0.99$\times$ (31) \\
\hline
\end{tabular}
\end{table*}

\begin{table*}[t]
\caption{Per-trial breakdown of the 14 physical-robot trials on the Kinova Gen3 arm. For each trial we report initial plan length, span, and planning time; full-horizon replanning count, total replan planner time, and total replan wall time (including state synchronization); total skill execution time; and planner-time share of combined planner and execution time (excluding state synchronization). All 14 trials reached the goal.}
\label{app:tab:robot-trials}
\centering
\scriptsize
\setlength{\tabcolsep}{3.5pt}
\begin{tabular}{ccccccccc}
\hline
Trial & Init.\ len. & Init.\ span & Init.\ planning (s) & Replans & Replan planner (s) & Replan wall (s) & Exec.\ (s) & Plan share (\%) \\
\hline
1 & 3 & 2 & 2.07 & 0 & -- & -- & 18.8 & 9.9 \\
2 & 3 & 2 & 3.16 & 0 & -- & -- & 41.9 & 7.0 \\
3 & 5 & 3 & 2.49 & 0 & -- & -- & 60.1 & 4.0 \\
4 & 5 & 3 & 3.37 & 1 & 1.21 & 2.71 & 52.6 & 8.0 \\
5 & 3 & 2 & 1.78 & 0 & -- & -- & 20.4 & 8.0 \\
6 & 4 & 3 & 4.49 & 1 & 1.76 & 3.04 & 41.9 & 13.0 \\
7 & 5 & 3 & 3.82 & 3 & 6.67 & 12.18 & 118.7 & 8.1 \\
8 & 4 & 3 & 3.38 & 0 & -- & -- & 60.7 & 5.3 \\
9 & 8 & 3 & 2.93 & 1 & 1.27 & 2.84 & 43.5 & 8.8 \\
10 & 1 & 1 & 1.18 & 0 & -- & -- & 13.0 & 8.3 \\
11 & 5 & 4 & 2.63 & 1 & 1.03 & 2.41 & 51.5 & 6.6 \\
12 & 4 & 3 & 3.23 & 1 & 1.63 & 3.25 & 50.2 & 8.8 \\
13 & 5 & 3 & 2.55 & 1 & 4.32 & 6.88 & 59.1 & 10.4 \\
14 & 5 & 2 & 2.72 & 0 & -- & -- & 49.0 & 5.3 \\
\hline
Summary & 4.5 (1--8) & 3.0 (1--4) & 2.83 (1.18--4.49) & 9 (7 trials) & 1.63 (1.03--4.32)$^\dagger$ & 3.24 (2.41--6.88)$^\dagger$ & 49.6 (13.0--118.7) & 8.1 (4.0--13.0) \\
\hline
\end{tabular}

\vspace{2pt}
{\scriptsize Summary row reports medians (ranges) across all 14 trials, except Replans (total count across trials) and replanning times ($^\dagger$per-call median and range across the 9 individual replanning calls; Trial~7 executed 3 replans taking 2.44\,s, 2.66\,s, and 1.57\,s planner time and 4.35\,s, 4.59\,s, and 3.24\,s wall time).}
\end{table*}